%% file: main.tex
\documentclass[conference]{IEEEtran}
\usepackage{cite}
\usepackage{amsmath,amssymb,amsfonts}
\usepackage{array,multirow,booktabs}
\usepackage{url,graphicx,textcomp,xcolor,microtype}
\input{math_commands.tex}

\usepackage{hyperref}
\def\citep{\cite}
\def\citet#1{\cite{#1}}
\def\citeauthor#1{\cite{#1}}
\def\citeyear#1{\cite{#1}}
\title{Learning What to Transfer: Permission-Routed Mechanism Experts for Multimodal Short-Video Misinformation Detection}
\author{\IEEEauthorblockN{Yanyu Li and Liang Han}\\\IEEEauthorblockA{Department of Computer Science and Technology, Harbin Institute of Technology, Shenzhen, China}}
\begin{document}\maketitle
\begin{abstract}
Detecting misinformation in short videos requires reasoning over both internal multimodal content and external event evidence. Existing methods often fuse heterogeneous internal cues into a shared representation or directly incorporate retrieved precedents, overlooking differences among manipulation mechanisms and the transferability of external information. To address this issue, we propose Permission-Routed Mechanism Experts (PRME). PRME assigns soft Strong, Weak, and No permissions to retrieved precedents: Strong permits factual feature transfer and mechanism guidance, Weak retains only mechanism-level priors, and No relies solely on internal evidence. A shared pool of mechanism-specific experts then performs specialized authenticity reasoning. Experiments on FakeSV and FakeTT demonstrate that PRME consistently improves retrieval-augmented misinformation detection, achieving notable gains on the FakeSV temporal and event splits and the FakeTT temporal split. Ablation and relation-stratified analyses further validate the effectiveness of permission-aware evidence transfer and mechanism-specific expert routing.
\end{abstract}
\input{sections/introduction}\input{sections/related_work}
\begin{figure*}[t]\centering\includegraphics[width=0.98\textwidth]{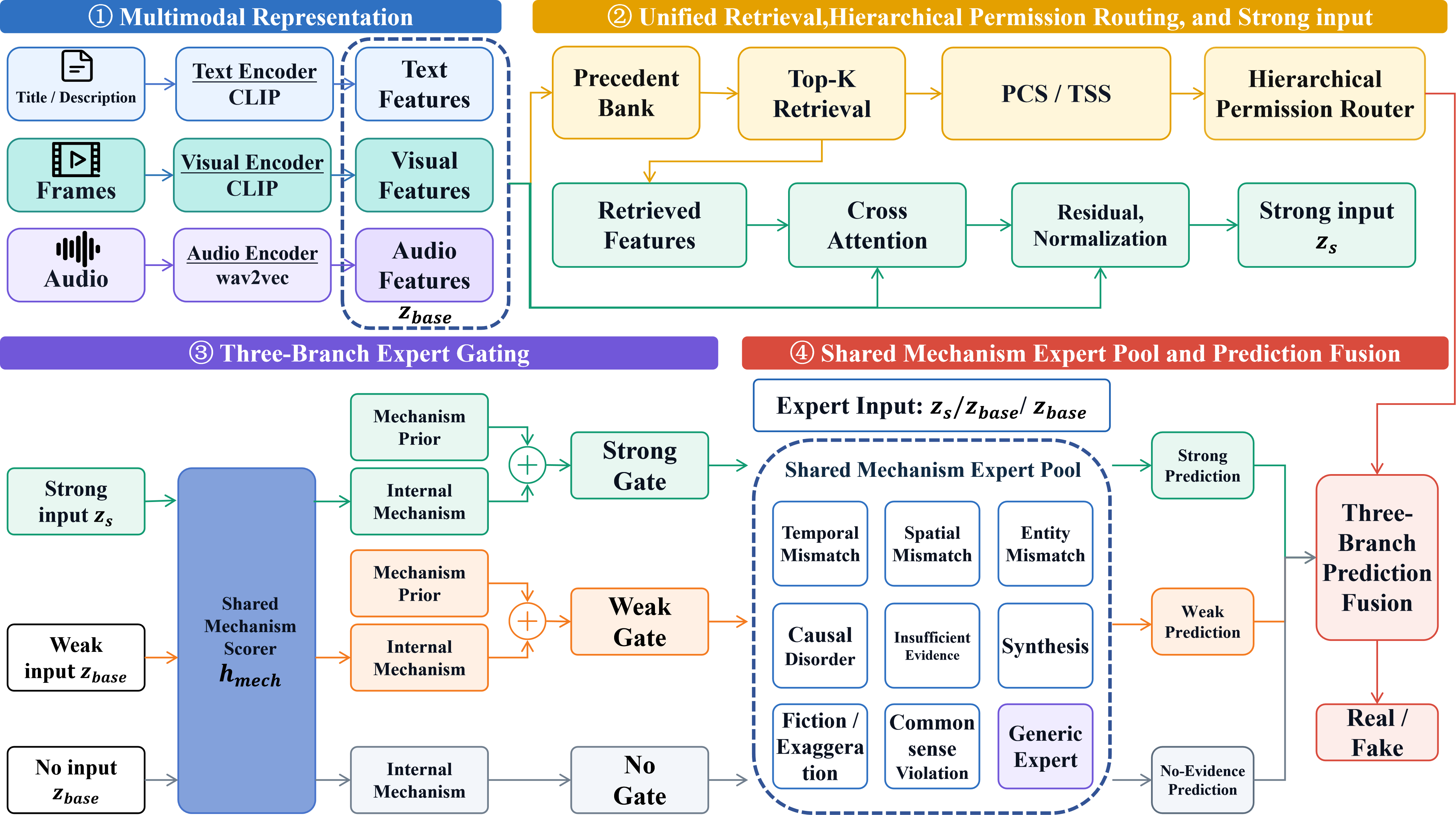}\caption{Overview of PRME. The router controls both branch contribution and information access: only Strong may inject retrieved precedent features, Weak receives mechanism priors without factual transfer, and No uses internal evidence only.}\label{fig:overview}\end{figure*}
\input{sections/method}\input{sections/experiments}\input{sections/conclusion}
\subsection*{AI use statement} Generative AI tools were used to assist the sample-wise manipulation-type annotation described in Appendix~\ref{app:dataset_annotation}, and for language editing, formatting assistance, and manuscript layout refinement. The annotation procedure, evidence-matching constraints, and prompts are documented in the appendix. The authors take responsibility for the final manuscript, reported experiments, and all AI-assisted text or artifacts.
\subsection*{Reproducibility statement} The main paper specifies the model architecture, routing equations, training objectives, datasets, evaluation protocol, and principal hyperparameters. The appendix provides the annotation protocol, implementation details, complete results, robustness analyses, and additional ablations needed to reproduce and audit the reported findings.
\bibliographystyle{IEEEbib}\bibliography{references}\appendix\numberwithin{equation}{section}\numberwithin{table}{section}\numberwithin{figure}{section}\input{sections/appendix}\end{document}

%% file: math_commands.tex
\usepackage{amsmath,amsfonts,bm}

\def\eqref#1{equation~\ref{#1}}

\def\1{\bm{1}}

\DeclareMathAlphabet{\mathsfit}{\encodingdefault}{\sfdefault}{m}{sl}
\SetMathAlphabet{\mathsfit}{bold}{\encodingdefault}{\sfdefault}{bx}{n}



%% file: sections/introduction.tex
\section{Introduction}

Online misinformation can distort public understanding, erode trust in information systems, and disrupt responses to emerging events. Short-video platforms have become important channels of information dissemination, where low production costs and rapid redistribution accelerate the spread of deceptive content. Unlike text- or image-based misinformation, short-video misinformation is often semantic and event-dependent rather than purely synthetic: authentic footage may be paired with a false context, such as an incorrect location, an outdated event, a replaced subject, or a distorted causal relation. Its detection therefore requires joint reasoning over multimodal content and the event claims conveyed by that content \citep{qi2023fakesv,bu2024fakingrecipe}.

Existing methods follow two complementary directions. \textbf{Internal-evidence methods} assess authenticity from the query video by integrating multimodal content and social context, with recent work modeling content heterogeneity, editing patterns, modality bias, rationales, and multiple detection views \citep{choi2021topic,qi2023fakesv,bu2024fakingrecipe,zong2025tgfc,hong2025real,li2026mva}. \textbf{External-evidence methods} retrieve event neighbors, debunking videos, historical precedents, or related narratives for cross-instance verification \citep{qi2023need,chen2026truelens,li2026ramm}. Despite their complementary strengths, current research still faces \textbf{uncontrolled evidence transfer} and \textbf{incomplete mechanism modeling}.

\begin{figure}[t]
\centering
\includegraphics[width=0.98\columnwidth]{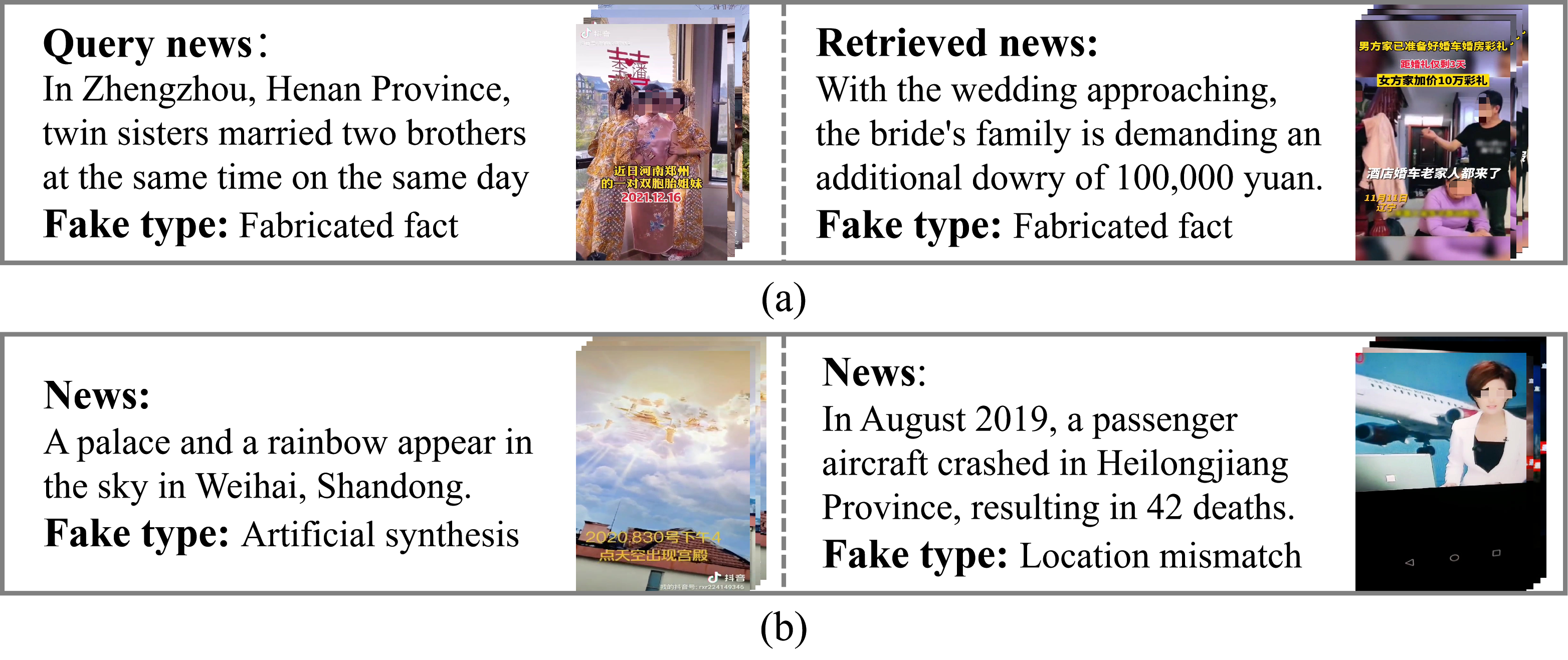}
\caption{Illustrations of the two challenges. (a) The query and precedent share a broad marriage-related topic but involve different entities and event, making factual transfer unsafe. (b) Different misinformation mechanisms require mechanism-specific evidence and reasoning.}
\label{fig:intro_examples}
\end{figure}

\paragraph{\textbf{Uncontrolled evidence transfer.}}
A detector may use a retrieved precedent without determining whether it is transferable or which information can be safely transferred. In Fig.~\ref{fig:intro_examples}(a), a query claiming that ``twin sisters married two brothers'' retrieves a video about a bride-price dispute. Although semantically related, the videos involve different people and events, so direct factual transfer may create invalid analogies. The precedent may nevertheless reveal abstract manipulation mechanisms, such as fabricated facts or subject mismatch. Existing methods rank, filter, or weight evidence using semantic similarity, retrieval confidence, quality, or sufficiency \citep{atanasova2022insufficient,pan2025derm,wei2025ease,ding2026exdr}, but do not separate factual transfer from mechanism transfer. As a result, weak precedents are either injected with inadequate constraints or discarded despite their potentially useful mechanism-level cues.

\paragraph{\textbf{Incomplete mechanism modeling.}}
Different misinformation types require different evidence and reasoning. In Fig.~\ref{fig:intro_examples}(b), the ``palace in the sky'' case involves visual synthesis, whereas the aircraft-crash report involves a location mismatch. The former requires detecting manipulated visual content; the latter requires verifying geographic context. A shared representation can obscure these decisive cues and limit the use of relevant external evidence. Although prior work has modeled creation patterns \citep{bu2024fakingrecipe} and multi-view evidence from content, emotion, and publisher profiles \citep{li2026mva}, it does not explicitly distinguish misinformation mechanisms or reason about each case accordingly.

\paragraph{Motivation: relation-dependent retrieval.}
On the FakeSV temporal test set, reproduced TrueLens reaches 96.30\% Accuracy when a same-event precedent can be retrieved, but drops to 87.30\% when only similar-event precedents are available and 87.80\% for same-topic precedents. Importantly, weaker relations are not entirely uninformative: 93.91\% of similar-event cases and all same-topic cases still have at least one retrieved reference sharing a manipulation mechanism with the target. This gap motivates us to isolate how retrieved information is used. Event-consistent precedents may support factual transfer, whereas weaker precedents should be prevented from altering query facts and used only for mechanism-level guidance when appropriate.

Based on this finding, we propose \textbf{Permission-Routed Mechanism Experts (PRME)}, comprising a hierarchical permission router, three permission-specific branches, and a pool of mechanism-aware experts. The router assigns soft \textsc{Strong}, \textsc{Weak}, or \textsc{No} permissions. \textsc{Strong} allows both factual representations and mechanism priors; \textsc{Weak} blocks direct precedent-feature injection while retaining mechanism-level guidance; and \textsc{No} removes external information and relies solely on internal evidence. PRME also includes eight specialist experts and a general expert for conservative fallback. PRME thus turns retrieval augmentation into permission-aware transfer and generic multimodal fusion into mechanism-specific reasoning.

Our contributions are threefold:
\begin{itemize}
\item We formulate retrieval-augmented short-video misinformation detection as event-relation-conditioned information transfer and distinguish factual transferability from mechanism transferability.
\item We develop a permission-aware architecture with \textsc{Strong}, \textsc{Weak}, and \textsc{No} routes that grant different access rights to external information, preventing weak precedents from altering the query's factual representation.
\item We introduce mechanism-aware expert routing that converts weak precedents into constrained manipulation priors while preserving an internal-evidence fallback. On FakeSV, PRME outperforms the reproduced TrueLens baseline by 0.75 and 2.54 Macro-F1 points on the temporal and event splits, respectively. On FakeTT, it improves temporal Macro-F1 by 2.04 points and remains effectively tied under event isolation.
\end{itemize}

%% file: sections/related_work.tex
\section{Related Work}

\paragraph{Internal-evidence misinformation detection.}
Multimodal misinformation detection models authenticity through cross-modal relations, including event-invariant representations \citep{wang2018eann}, joint text--image modeling \citep{singhal2019spotfake}, and cross-modal consistency learning \citep{zhou2020safe,chen2022cafe}. Short-video methods further integrate temporal visual content, audio, transcripts, social context, and publisher information, with recent work exploring topic-agnostic representations \citep{choi2021topic}, multimodal--social fusion \citep{qi2023fakesv}, creation patterns \citep{bu2024fakingrecipe}, modality-bias mitigation \citep{zong2025tgfc}, rationale-based reasoning \citep{hong2025real}, and multi-view aggregation \citep{li2026mva}. These methods largely fuse heterogeneous cues into a shared authenticity representation rather than explicitly routing cases by manipulation mechanism.

\paragraph{Retrieval-augmented verification.}
External evidence is useful when event context is absent from the query. NEED retrieves neighboring and debunking videos \citep{qi2023need}, TrueLens incorporates real and fake precedents \citep{chen2026truelens}, and related work uses retrieved narratives for cross-instance verification \citep{li2026ramm}. Other studies model evidence sufficiency, quality, adaptive use, or retrieval confidence \citep{atanasova2022insufficient,pan2025derm,wei2025ease,ding2026exdr}. They mainly decide whether evidence should be selected or trusted, whereas PRME distinguishes factual transfer from mechanism-level guidance so that weakly related precedents can contribute abstract manipulation cues without overwriting query facts.

\paragraph{Expert specialization.}
Mixture-of-Experts models route heterogeneous inputs to specialized subnetworks \citep{jacobs1991moe,shazeer2017moe,fedus2022switch}. Misinformation experts have been organized by domains \citep{nan2021mdfend}, multimodal views \citep{ying2023bmr}, or text--video authenticity combinations \citep{wang2025fakesvvlm}. PRME instead organizes experts around manipulation mechanisms and couples expert routing with explicit permissions over external-evidence transfer.

%% file: sections/method.tex
\section{Permission-Routed Mechanism Experts}
\label{sec:method}

\subsection{Problem Formulation and Overview}
Let $q$ denote a short-video post with textual, visual, and audio inputs $\{x_q^m\}_{m\in\mathcal{M}}$, where $\mathcal{M}=\{t,v,a\}$, and authenticity label $y\in\{0,1\}$ ($0$: authentic, $1$: fake). For each evaluation partition, a unified precedent bank $\mathcal{B}$ is constructed exclusively from the training set. Query self-matches are removed, and no test sample or test-derived representation is inserted into $\mathcal{B}$.

Given $q$, PRME retrieves a candidate set $\mathcal{R}_q\subset\mathcal{B}$ and computes soft routing weights for three permission branches: \textsc{Strong}, \textsc{Weak}, and \textsc{No}. \textsc{Strong} permits direct feature interaction with the highest-ranked precedent and mechanism guidance; \textsc{Weak} blocks factual feature transfer but retains a precedent-derived mechanism prior; and \textsc{No} removes all precedent-derived inputs. Each branch constructs an expert input and expert-gating logits, all branches are evaluated by a shared mechanism-expert pool, and their predictions are fused by the permission weights.

\subsection{Multimodal Representation and Retrieval}
For each available modality $m$, a modality-specific encoder $E_m$ followed by a feed-forward projection $F_m$ produces a sequence representation $H_q^m\in\mathbb{R}^{L_m\times d}$ in a shared $d$-dimensional space. We mean-pool each sequence and average the available modalities:
\begin{align}
H_q^m&=F_m(E_m(x_q^m)),\\[-2pt]
\bar h_q^m&=\operatorname{Pool}(H_q^m),\\[-2pt]
z_{\mathrm{base}}&=\operatorname{LN}\!\left(\frac{1}{|\mathcal M_q|}\sum_{m\in\mathcal M_q}\bar h_q^m\right),
\label{eq:base_rep}
\end{align}
where $\mathcal M_q\subseteq\mathcal M$ is the set of available modalities, $\operatorname{Pool}$ is mean pooling, and $\operatorname{LN}$ is layer normalization. The same processing is applied to every precedent $r\in\mathcal B$, yielding $H_r^m$ and $\bar h_r^m$.

For each modality, query--precedent similarity is $s_r^m=\cos(\bar h_q^m,\bar h_r^m)$. We rank precedents by a weighted multimodal retrieval score
\begin{equation}
s_r^{\mathrm{ret}}=\sum_{m\in\mathcal M_q}\eta_m s_r^m,\qquad \sum_{m\in\mathcal M_q}\eta_m=1,
\label{eq:retrieval}
\end{equation}
and take the top-$k$ items as $\mathcal R_q$. Unlike designs that maintain separate authentic/fake memories, this unified training-only bank leaves the decision of \emph{how} a retrieved item may be used to the permission router.

\subsection{Hierarchical Permission Routing}
A single retrieval score is insufficient for transfer control: surface/perceptual correspondence is more relevant to direct factual reuse, whereas semantic and event-level agreement can still support mechanism reasoning even when factual transfer is unsafe. For each $r\in\mathcal R_q$, PRME therefore computes perceptual consistency (PCS) and textual semantic support (TSS):
\begin{align}
s_r^{\mathrm{pcs}}&=\sum_{m\in\mathcal M_q}\gamma_m s_r^m,
\label{eq:pcs}\\[-2pt]
s_r^{\mathrm{tss}}&=\sum_{m\in\mathcal M_q}\beta_m s_r^m+\beta_e\delta_r^e,
\label{eq:tss}
\end{align}
where $\delta_r^e=1$ when query and precedent share the dataset-provided $event\_id$ and $0$ otherwise. The modality coefficients and the $\beta_e=0$ ablation are specified in Appendix~\ref{app:implementation_details}. We summarize the retrieved set by $P=\max_r s_r^{\mathrm{pcs}}$ and $S=\max_r s_r^{\mathrm{tss}}$.

Rather than a flat three-way softmax, PRME grants the strongest permission first and allocates only its residual mass to weaker routes:
\begin{align}
p_s&=\sigma((P-\tau_s)/T_r),\qquad
\tilde p_w=\sigma((S-\tau_w)/T_r),\nonumber\\[-2pt]
p_w&=(1-p_s)\tilde p_w,\qquad
p_n=(1-p_s)(1-\tilde p_w).
\label{eq:hierarchical_route}
\end{align}
Here $\tau_s$ and $\tau_w$ are the Strong/Weak thresholds, $T_r>0$ is the routing temperature, and $\mathbf p=[p_s,p_w,p_n]$ sums to one. The hierarchy implements a conservative transfer order: direct factual transfer must pass the stricter perceptual gate; otherwise semantic support may grant mechanism-only transfer; the remaining mass falls back to internal evidence. The router is score-based and receives no direct authenticity-label supervision.

\subsection{Permission-Specific Evidence Construction}
Let $\mathcal A=\{1,\ldots,N\}$ index the manipulation mechanisms. Every training precedent stores a mechanism-affinity vector $\widetilde{\mathbf a}_r\in[0,1]^N$ defined in Eq.~\eqref{eq:mech_target}. A shared mechanism scorer $h_{\mathrm{mech}}:\mathbb R^d\!\rightarrow\!\mathbb R^N$, implemented as a three-layer MLP with ReLU activations and dropout, produces internal mechanism logits. The notation $[\cdot;\cdot]$ denotes concatenation, and $b_0$ is a learnable gate logit for the general expert. Each branch $c\in\{s,w,n\}$ outputs an expert input $z_c$ and gate logits $\mathbf u_c\in\mathbb R^{N+1}$.

\paragraph{Strong: factual and mechanism transfer.}
Let $r_1$ be the highest-ranked precedent under Eq.~\eqref{eq:retrieval}. For each modality, the query attends to the corresponding precedent sequence:
\begin{align}
\widetilde H_s^m&=\operatorname{LN}\!\left(H_q^m+\alpha\operatorname{MHA}_m(H_q^m,H_{r_1}^m,H_{r_1}^m)\right),
\label{eq:strong_attention}\\[-2pt]
z_s&=\operatorname{LN}\!\left(\frac{1}{|\mathcal M_q|}\sum_{m\in\mathcal M_q}\operatorname{Pool}(\widetilde H_s^m)\right),
\label{eq:strong_input}\\[-2pt]
\mathbf u_s&=[h_{\mathrm{mech}}(z_s)+\lambda_s\widetilde{\mathbf a}_{r_1};\,b_0].
\label{eq:strong_gate}
\end{align}
$\operatorname{MHA}_m$ is modality-specific multi-head attention and $\alpha$ controls precedent feature injection. Strong is the \emph{only} branch in which precedent features can directly alter the query representation; $\lambda_s$ controls the accompanying mechanism prior.

\paragraph{Weak: mechanism transfer without factual injection.}
Weak preserves the internal representation, $z_w=z_{\mathrm{base}}$, and aggregates only precedent mechanism affinities using TSS-normalized weights:
\begin{align}
\omega_r&=\frac{\exp(s_r^{\mathrm{tss}}/T_p)}{\sum_{r'\in\mathcal R_q}\exp(s_{r'}^{\mathrm{tss}}/T_p)},\\[-2pt]
\boldsymbol\pi_w&=\operatorname{clip}\!\left(\sum_{r\in\mathcal R_q}\omega_r\widetilde{\mathbf a}_r,0,1\right),
\label{eq:weak_prior}\\[-2pt]
\mathbf u_w&=[h_{\mathrm{mech}}(z_w)+\lambda_w\boldsymbol\pi_w;\,b_0].
\label{eq:weak_gate}
\end{align}
Here $T_p>0$ is the prior-aggregation temperature and clipping is element-wise. Thus Weak precedents may indicate \emph{how} a query could be manipulated without injecting their entities, locations, times, or causal sequence into the query features.

\paragraph{No: internal-evidence fallback.}
No discards all precedent-derived inputs:
\begin{equation}
z_n=z_{\mathrm{base}},\qquad
\mathbf u_n=[\lambda_n h_{\mathrm{mech}}(z_n);\,b_0+\lambda_0].
\label{eq:no_gate}
\end{equation}
$\lambda_n$ scales mechanism-expert logits, while $\lambda_0$ increases accessibility of the general expert when neither factual nor mechanism-level transfer is reliable.

\subsection{Mechanism Experts and Prediction}
The shared pool contains $N=8$ mechanism experts for temporal mismatch, spatial mismatch, entity mismatch, causal disorder, insufficient evidence, synthesis, fabricated/exaggerated facts, and commonsense violation, plus a general expert $E_0$. Each $E_j:\mathbb R^d\!\rightarrow\!\mathbb R^2$ is an independently parameterized feed-forward classifier head; $h_{\mathrm{mech}}$ is used to construct the gates rather than to directly classify authenticity. For branch $c\in\{s,w,n\}$,
\begin{align}
\mathbf g_c&=\operatorname{Softmax}(\mathbf u_c/T_g),
\label{eq:expert_gate}\\[-2pt]
\boldsymbol\ell_c&=\sum_{j\in\mathcal A}g_{c,j}E_j(z_c)+g_{c,0}E_0(z_c),\\[-2pt]
\boldsymbol\ell&=p_s\boldsymbol\ell_s+p_w\boldsymbol\ell_w+p_n\boldsymbol\ell_n,\qquad
\widehat{\mathbf y}=\operatorname{Softmax}(\boldsymbol\ell).
\label{eq:route_fusion}
\end{align}
$T_g>0$ is the expert-gating temperature. Importantly, the same permission variable governs both branch contribution and external-information access, so routing is not merely a mixture weight over otherwise identical experts.

\subsection{Training Objective}
For a training set $\mathcal D=\{(\mathbf x_i,y_i)\}_{i=1}^M$, authenticity is supervised by two-class cross-entropy,
\begin{equation}
\mathcal L_{\mathrm{cls}}=-\frac1M\sum_{i=1}^M\sum_{b\in\{0,1\}}y_{i,b}\log \widehat y_{i,b}.
\label{eq:cls_loss}
\end{equation}
Fake samples additionally have non-exclusive mechanism annotations $\mathbf a_i\in\{0,1\}^N$, used only for training-time auxiliary supervision and analysis. Because these annotations need not exhaust all plausible mechanisms, we form a smoothed mechanism-affinity target
\begin{equation}
\widetilde{\mathbf a}_i=
\begin{cases}
\mathbf 1, & y_i=0,\\
\mathbf a_i+\rho(\mathbf 1-\mathbf a_i), & y_i=1,
\end{cases}
\label{eq:mech_target}
\end{equation}
where $\rho\in[0,1]$ assigns weak affinity to unmarked fake mechanisms. For authentic samples, the dense target avoids selecting a particular manipulation mechanism; for fake samples, smoothing avoids treating every unannotated mechanism as a certain negative. The same vectors are stored with training precedents and used by Strong and Weak. In the target-construction ablation \emph{Authentic target $\mathbf 0$}, only the authentic-sample target is replaced by $\mathbf 0$; fake-sample targets remain unchanged.

Mechanism supervision follows the same route mixture as authenticity prediction. Let $\mathbf s_{i,c}=h_{\mathrm{mech}}(z_{i,c})$ and $\overline{\mathbf s}_i=\sum_{c\in\{s,w,n\}}p_{i,c}\mathbf s_{i,c}$. With per-mechanism positive weights $\boldsymbol\xi$ estimated from the training targets, define
\begin{align}
\ell_i^{\mathrm{mech}}&=-\frac1N\sum_{j=1}^N\!\Big[\xi_j\widetilde a_{i,j}\log\sigma(\overline s_{i,j})\nonumber\\
&\quad+(1-\widetilde a_{i,j})\log\bigl(1-\sigma(\overline s_{i,j})\bigr)\Big],\nonumber\\[-2pt]
\mathcal L_{\mathrm{mech}}&=\omega_r\frac{1}{|\mathcal D_r|}\sum_{i\in\mathcal D_r}\ell_i^{\mathrm{mech}}\nonumber\\
&\quad+\omega_f\frac{1}{|\mathcal D_f|}\sum_{i\in\mathcal D_f}\ell_i^{\mathrm{mech}},
\label{eq:mech_loss}
\end{align}
where $\mathcal D_r$ and $\mathcal D_f$ are authentic/fake subsets and $\omega_r,\omega_f$ prevent either class from dominating the auxiliary loss.

To discourage expert collapse, we average gates across samples and permission branches, $\overline{\mathbf g}=\frac{1}{3M}\sum_i\sum_{c\in\{s,w,n\}}\mathbf g_{i,c}$, and penalize deviation from uniform expert utilization:
\begin{equation}
\begin{aligned}
\mathcal L_{\mathrm{bal}}&=\left\|\overline{\mathbf g}-\frac{1}{N+1}\mathbf 1_{N+1}\right\|_2^2,\\
\mathcal L&=\mathcal L_{\mathrm{cls}}+\lambda_{\mathrm{mech}}\mathcal L_{\mathrm{mech}}+\lambda_{\mathrm{bal}}\mathcal L_{\mathrm{bal}}.
\end{aligned}
\label{eq:total_loss}
\end{equation}
Additional coefficient, architecture, optimization, and ablation-implementation details are given in Appendix~\ref{app:implementation_details}.

%% file: sections/experiments.tex
\section{Experiments}
\label{sec:experiments}

\subsection{Experimental Setup}
\paragraph{Datasets and protocol.}
FakeSV contains 3,624 Chinese Douyin/Kuaishou videos (1,810 fake and 1,814 real; 39.88 s average), and FakeTT contains 1,991 English TikTok videos associated with Snopes events (1,172 fake and 819 real; 47.69 s average) \citep{qi2023fakesv,bu2024fakingrecipe}. Following the original study, each dataset is segmented in two ways: by event and by time. Each model and precedent bank is trained independently within its dataset. Mechanism labels are used only for training-time auxiliary supervision and analysis.

\paragraph{Baselines and implementation.}
We compare with unimodal, conventional multimodal, retrieval-augmented, and multi-expert detectors. We retain TrueLens feature pipeline: 16 visual/audio segments, CN-CLIP-L14 on FakeSV, LongCLIP-L14 on FakeTT, Wav2Vec audio, Whisper transcripts, and MLLM theme/storyline text. Hidden size is 256, batch size 32, learning rate $5\times10^{-5}$, weight decay $5\times10^{-4}$, dropout 0.30, and training lasts at most 20 epochs with AdamW and early stopping. Defaults are $k=10$, $(\tau_s,\tau_w)=(0.82,0.65)$, $T_r=0.10$, and $T_g=2.0$. We report ACC, Macro-F1 (M-F1), Macro-Precision (M-P), and Macro-Recall (M-R).

\subsection{Performance Comparison and Analysis}
Table~\ref{tab:main_comparison} shows a split-dependent performance gap across both datasets. Relative to reproduced TrueLens, PRME gains +0.74/+0.75 ACC/M-F1 points on FakeSV temporal and +2.53/+2.54 on FakeSV event; on FakeTT temporal the gains are +2.08/+2.04. Event isolation is intentionally harder because same-event overlap is removed, reducing opportunities for reliable factual transfer and lowering absolute scores. On FakeTT event, the two methods are effectively tied (ACC $-0.25$, M-F1 $+0.08$); paired-bootstrap intervals span zero and event-fold standard deviations are about 4--6 points (Appendix~\ref{tab:app_paired}). We therefore interpret the strong temporal gains and FakeSV event gains as the stable improvements, while avoiding a claim of a reliable FakeTT event advantage.

\begin{table}[!t]
\centering
\caption{Compact comparison on FakeSV and FakeTT (\%). T/E denote temporal/event splits. We report ACC and Macro-F1; complete M-P/M-R results and provenance are in Appendix~\ref{tab:app_full_fakesv} and Appendix~\ref{tab:app_full_fakett}. $\dagger$: unified baseline values reported by TrueLens; $\ddagger$: original paper; $\ast$: matched reproduction; --: unavailable.}
\label{tab:main_comparison}
\scriptsize
\setlength{\tabcolsep}{2.5pt}
\renewcommand{\arraystretch}{0.86}
\resizebox{0.96\linewidth}{!}{%
\begin{tabular}{lrrrrrrrr}
\toprule
& \multicolumn{4}{c}{FakeSV} & \multicolumn{4}{c}{FakeTT} \\
\cmidrule(lr){2-5}\cmidrule(lr){6-9}
Method & T-ACC & T-M-F1 & E-ACC & E-M-F1 & T-ACC & T-M-F1 & E-ACC & E-M-F1 \\
\midrule
\multicolumn{9}{l}{\emph{Unimodal}}\\
BERT$^{\dagger}$ &77.43&77.40&75.83&75.42&70.79&68.96&68.67&67.56\\
ViT$^{\dagger}$ &71.34&71.04&72.94&72.90&64.32&64.15&70.24&68.15\\
Wav2Vec$^{\dagger}$ &69.58&68.95&62.94&62.90&67.54&65.79&68.93&65.41\\
\midrule
\multicolumn{9}{l}{\emph{Conventional multimodal}}\\
TikTec$^{\dagger}$ &72.21&72.03&60.59&60.01&66.23&66.02&60.69&60.32\\
FANVM$^{\dagger}$ &78.89&78.41&76.54&76.49&73.24&72.29&75.43&73.42\\
CAFE$^{\dagger}$ &71.99&71.01&75.23&75.01&70.81&71.19&72.79&71.01\\
SV-FEND$^{\dagger}$ &80.83&80.34&78.81&78.80&77.14&75.68&76.68&75.42\\
FakingRecipe$^{\dagger}$ &85.01&85.00&80.53&80.52&80.01&78.23&75.25&73.90\\
ExMRD$^{\dagger}$ &86.34&85.99&79.90&79.06&85.01&84.12&\textbf{78.14}&74.90\\
TGFC-SVFN$^{\ddagger}$ &91.99&91.50&81.73&81.66&--&--&--&--\\
\midrule
\multicolumn{9}{l}{\emph{Multi-expert detector}}\\
AMFNVD$^{\ddagger}$ &87.26&87.00&--&--&84.28&82.21&--&--\\
\midrule
\multicolumn{9}{l}{\emph{Retrieval-augmented}}\\
SV-FEND-SNEED$^{\ddagger}$ &82.66&81.67&76.48&76.06&--&--&--&--\\
REAL$^{\dagger}$ &77.49&77.44&73.00&73.04&72.24&70.10&69.78&66.82\\
TrueLens$^{\ast}$ &\underline{93.47}&\underline{93.35}&\underline{88.44}&\underline{88.43}&\underline{85.55}&\underline{84.41}&\underline{78.12}&\underline{76.86}\\
\midrule

\textbf{PRME (ours)} &\textbf{94.21}&\textbf{94.10}&\textbf{90.97}&\textbf{90.97}&\textbf{87.63}&\textbf{86.45}&77.87&\textbf{76.94}\\
\bottomrule
\end{tabular}}
\end{table}

\begin{table}[!t]
\centering
\caption{Representative component ablations on the temporal splits of FakeSV and FakeTT. Macro-F1 mean $\pm$ standard deviation (\%).}
\label{tab:component_ablation}
\footnotesize
\setlength{\tabcolsep}{2.4pt}
\renewcommand{\arraystretch}{0.92}
\begin{tabular}{@{}lcc@{}}
\toprule
Variant & \shortstack{FakeSV\\Temporal} & \shortstack{FakeTT\\Temporal} \\
\midrule

\multicolumn{3}{@{}l}{\emph{Evidence-permission routing}}\\
Uniform branch weights
    & $93.859\pm0.466$ & $85.466\pm0.697$\\
Hard relation routing
    & $93.582\pm0.619$ & $84.577\pm1.545$\\
Random hard routing
    & $93.445\pm0.452$ & $84.752\pm1.895$\\
Strong-only branch
    & $93.802\pm0.456$ & $83.876\pm1.029$\\
Weak-only branch
    & $92.900\pm0.294$ & $83.804\pm0.657$\\
No-evidence-only branch
    & $93.383\pm0.541$ & $84.372\pm1.065$\\
$\beta_e=0$ & $93.408\pm0.439$ & $85.616\pm0.978$ \\
\midrule
\multicolumn{3}{@{}l}{\emph{Mechanism-aware expert gating}}\\
No Strong feature transfer
    & $93.133\pm0.236$ & $84.653\pm1.332$\\
No Strong mechanism prior
    & $93.640\pm0.487$ & $84.933\pm1.261$\\
No Weak mechanism prior
    & $93.895\pm0.488$ & $84.818\pm0.939$\\
No external mechanism priors
    & $93.615\pm0.191$ & $83.275\pm1.014$\\
Mechanism-agnostic MoE
    & $93.349\pm0.165$ & $84.674\pm1.257$\\
Authentic target $\mathbf{0}$ & $93.490\pm0.205$ & $84.570\pm0.710$\\
\midrule
\multicolumn{3}{@{}l}{\emph{General-expert fallback}}\\
No general expert
    & $94.018\pm0.235$ & $84.353\pm0.887$\\

\midrule
\multicolumn{3}{@{}l}{\emph{Capacity controls}}\\
Parameter-matched single expert
    & $93.438\pm0.181$ & $84.988\pm1.341$\\
Parameter-matched deep MLP
    & $93.358\pm0.447$ & $83.923\pm0.872$\\
Parameter-matched wide MLP
    & $92.864\pm0.618$ & $84.347\pm1.896$\\
\midrule
\multicolumn{3}{@{}l}{\emph{Training loss}}\\
$\mathcal{L}_{cls}$ only (no mechanism loss) & $93.721\pm0.746$ & $85.020\pm1.314$\\
No expert-balance loss & $93.795\pm0.360$ & $84.789\pm1.353$\\
\midrule
\textbf{Full PRME}
    & $\mathbf{94.103\pm0.513}$ & $\mathbf{86.450\pm1.113}$\\
\bottomrule
\end{tabular}
\end{table}

\paragraph{Component ablations.}
Table~\ref{tab:component_ablation} summarizes representative component ablations on the temporal splits of both datasets.

\noindent\textbf{(1) Evidence-permission routing.}
Full PRME outperforms uniform weighting, hard relation routing, and random hard routing by 0.244/0.984, 0.521/1.873, and 0.658/1.698 Macro-F1 points on FakeSV/FakeTT, respectively. All single-branch variants are lower, with Weak-only dropping 1.203/2.646 points. Setting the event-consistency coefficient in Eq.~\eqref{eq:tss} to $\beta_e=0$ removes the same-event term while retaining text/visual support and lowers Macro-F1 by 0.695/0.834 points. These results support sample-dependent soft routing and complementary branch fusion.

\noindent\textbf{(2) Mechanism-aware expert gating.}
Removing Strong feature transfer, all external priors, and mechanism-aware gating lowers Macro-F1 by 0.970/1.797, 0.489/3.175, and 0.754/1.776 points on FakeSV/FakeTT, respectively. The \emph{Authentic target $\mathbf{0}$} ablation replaces the default all-one target for authentic samples in Eq.~\eqref{eq:mech_target} with an all-zero vector, leaving fake-sample targets unchanged; it lowers Macro-F1 by 0.613/1.880 points. Together, these ablations support mechanism-specific gating and the default mechanism-target construction.

\noindent\textbf{(3) Fallback, capacity, and training controls.}
Removing the general expert changes Macro-F1 by $-0.086/-2.097$ points on FakeSV/FakeTT. Parameter-matched single/deep/wide alternatives are all below Full PRME, with drops of 0.665/1.462, 0.745/2.527, and 1.239/2.103 points, respectively, showing that the gains are not explained by parameter count, depth, or width alone. Removing mechanism supervision or expert balancing also reduces temporal Macro-F1 by 0.382/1.430 and 0.308/1.661 points.

\begin{figure}[t]
\centering
\begin{minipage}[t]{0.49\linewidth}
  \centering
  \includegraphics[width=\linewidth]{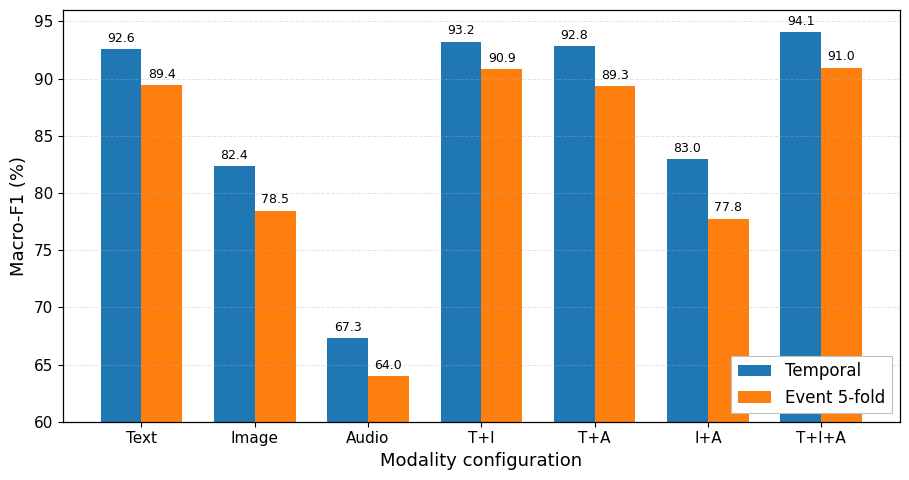}\\[-2pt]
  \textbf{(a)} Modality ablation
\end{minipage}\hfill
\begin{minipage}[t]{0.49\linewidth}
  \centering
  \includegraphics[width=0.94\linewidth]{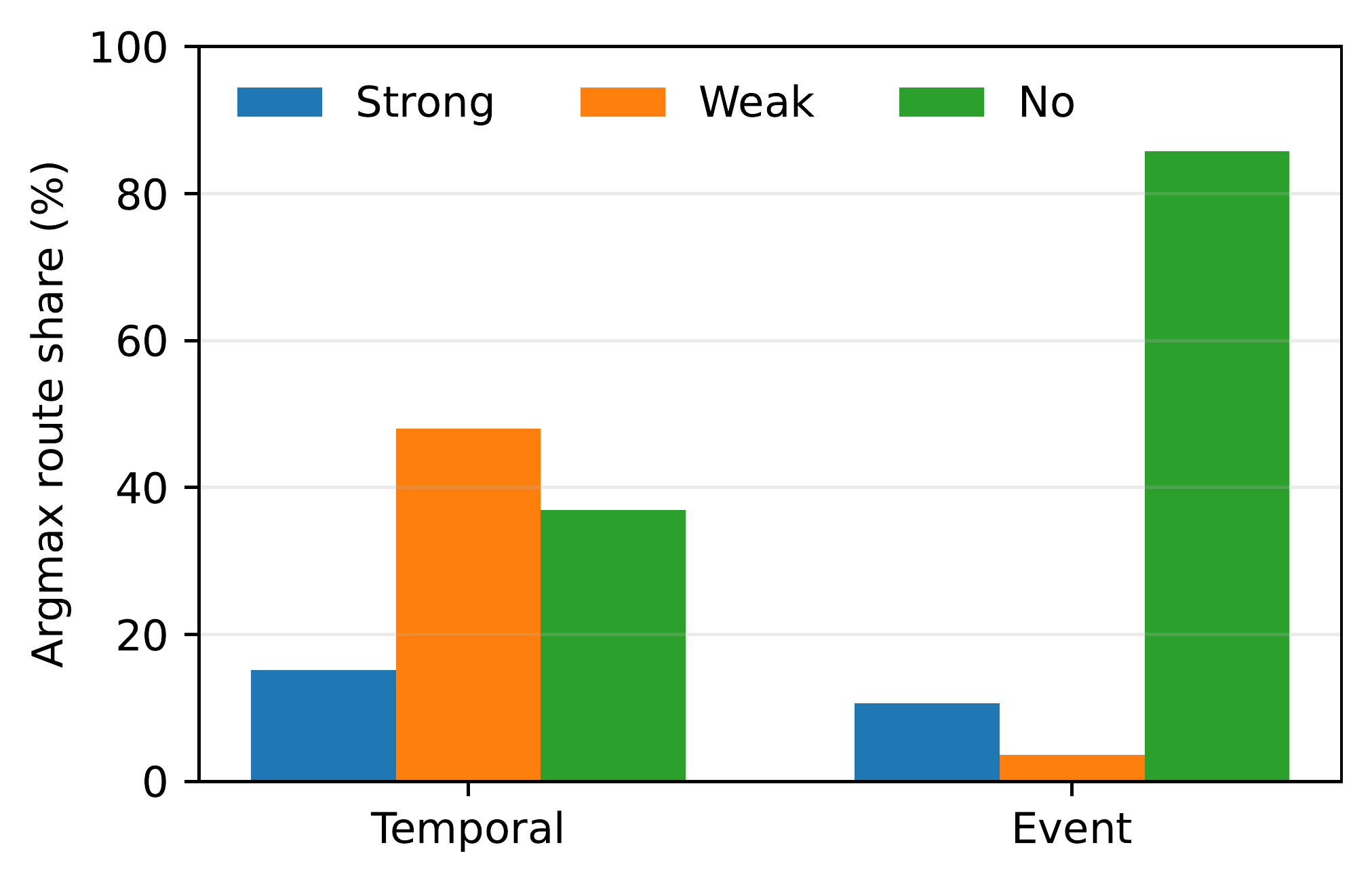}\\[-2pt]
  \textbf{(b)} Route distribution
\end{minipage}
\caption{FakeSV analyses. (a) End-to-end modality ablation: text is the strongest single modality and text+image is the strongest two-modality setting. (b) Argmax route distribution: event isolation shifts most samples to the internal No route.}
\label{fig:modality_routing}
\end{figure}

\noindent\textbf{(4) Modal ablation.}
As shown in Figure~\ref{fig:modality_routing}(a), text-only reaches 92.58/89.42 M-F1 on temporal/event splits. Text+image is strongest among two-modality settings and is only 0.11 points below full PRME on the event split; audio contributes more clearly temporally than under event isolation.

\subsection{Evidence Utilization Analysis}

Figure~\ref{fig:modality_routing}(b) shows that evidence utilization adapts to retrieval conditions. Under the temporal split, Strong and Weak branches dominate, whereas under event isolation 85.75\% of samples are routed to the No branch, indicating that PRME automatically suppresses unreliable external evidence when transferable references are unavailable.

Relation-stratified results further localize the gains: relative to TrueLens, PRME changes Accuracy by $-0.16$, $+1.22$, and $+5.42$ points for same-event, similar-event, and same-topic queries, respectively. The detailed paired intervals and significance tests are reported in Appendix~\ref{tab:app_relation_audit}; we treat this as evidence localization rather than a monotonicity claim because the similar-event interval crosses zero and the same-topic subset is small.

\begin{figure}[!t]
\centering
\begin{minipage}[t]{0.40\linewidth}
  \centering
  \includegraphics[width=0.90\linewidth]{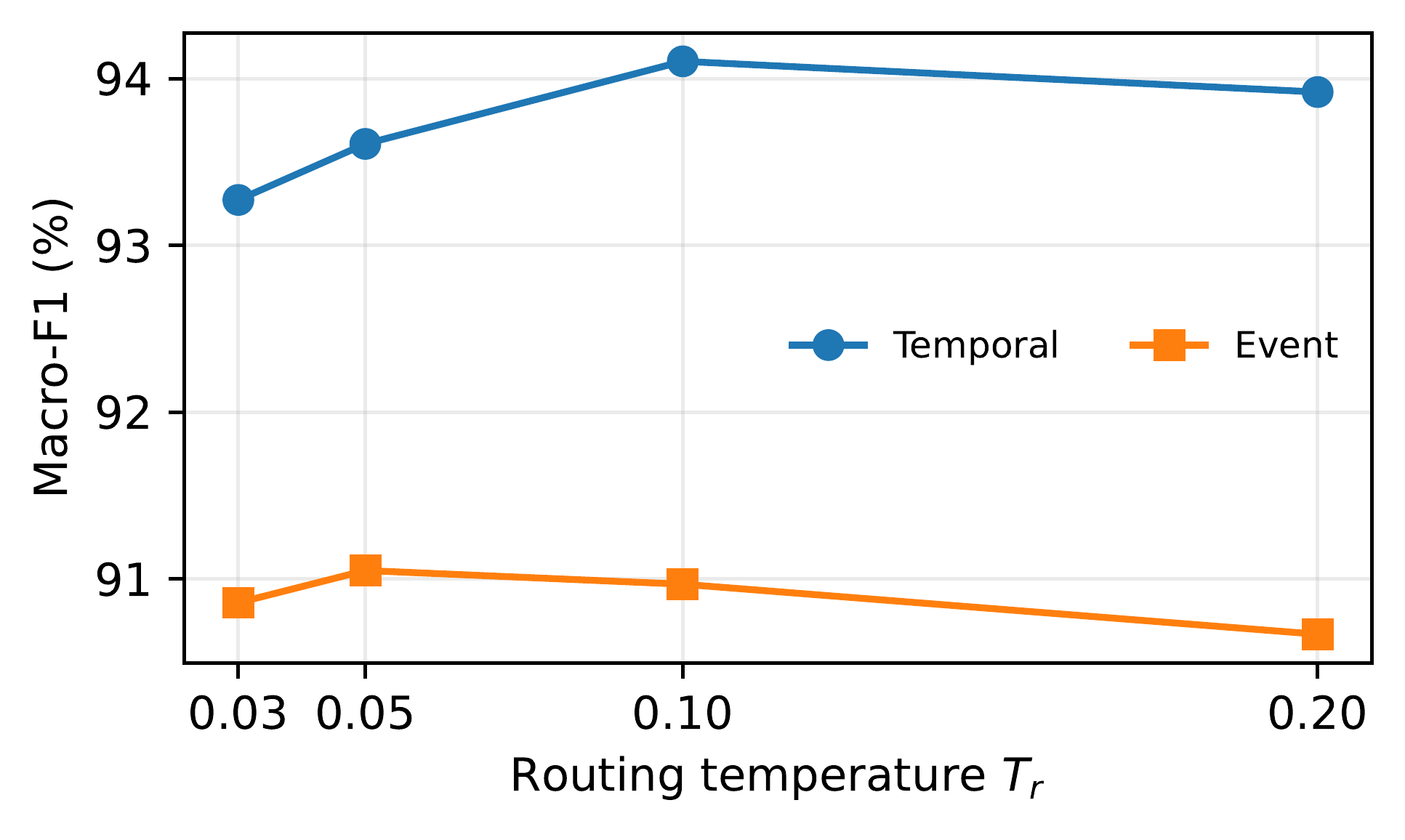}\\[-2pt]
  {\scriptsize (a) Routing temperature}
\end{minipage}\hfill
\begin{minipage}[t]{0.40\linewidth}
  \centering
  \includegraphics[width=0.90\linewidth]{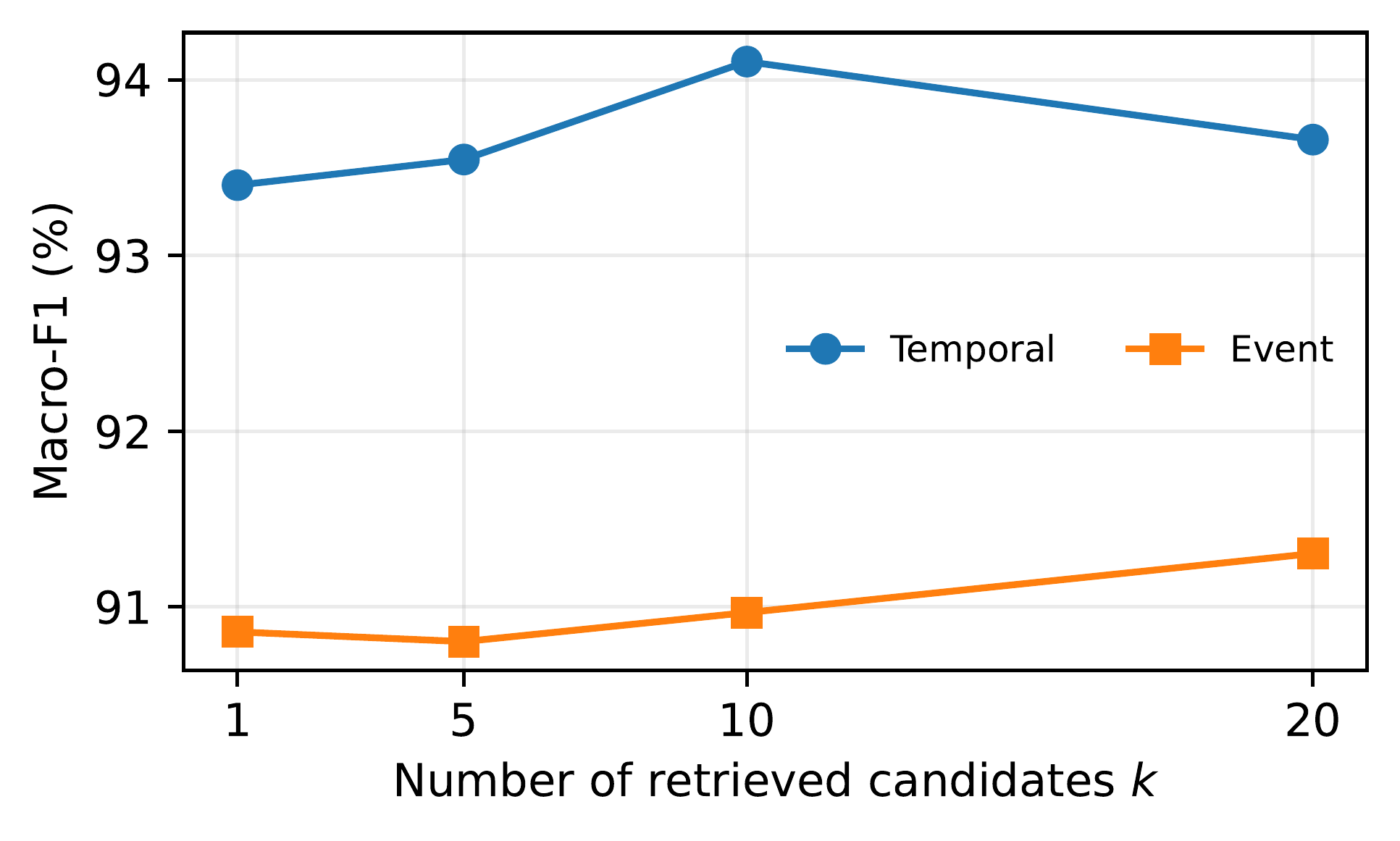}\\[-2pt]
  {\scriptsize (b) Retrieval size}
\end{minipage}
\caption{FakeSV sensitivity to routing temperature and retrieval size. Validation selects $T_r=0.10$ and $k=10$; the event gain at $k=20$ is within fold variation.}
\label{fig:retrieval_sensitivity}
\end{figure}

\paragraph{Sensitivity.}
Figure~\ref{fig:retrieval_sensitivity} reports routing-temperature and retrieval-size sensitivity on FakeSV. The validation-selected defaults $T_r=0.10$ and $k=10$ remain competitive on both splits; the small event increase at $k=20$ is below the across-fold standard deviation, so we retain the unified defaults.

%% file: sections/conclusion.tex
\section{Conclusion}
We presented Permission-Routed Mechanism Experts (PRME) for short-video misinformation detection. PRME jointly improves internal and external evidence modeling by combining mechanism-specific reasoning with permission-controlled precedent utilization. Mechanism experts enable specialized reasoning over diverse manipulation patterns from multimodal content, while the hierarchical Strong, Weak, and No router determines whether retrieved precedents contribute factual representations, mechanism priors, or no external information. Experiments on FakeSV and FakeTT demonstrate the effectiveness of the proposed framework across temporal and event settings. These results suggest that reliable short-video misinformation detection benefits from both specialized modeling of manipulation mechanisms and selective transfer of external evidence, rather than treating retrieved evidence as universally reusable.

%% file: sections/appendix.tex
\newenvironment{compactprompt}{%
  \par\begingroup\small
  \setlength{\parindent}{0pt}%
  \setlength{\parskip}{2pt}%
}{\par\endgroup}

\section{Additional Method Notes}
\label{app:method_details}
Section~\ref{sec:method} gives the complete architecture and training-objective equations. To avoid duplicating the main paper, we do not restate those equations here. The remaining appendices provide the dataset annotation protocol, implementation coefficients and optimization settings, ablation definitions, and complete experimental results; the implementation-specific settings are collected in Appendix~\ref{app:implementation_details}.

\section{Dataset Annotation and Empirical Findings}
\label{app:dataset_annotation}

\subsection{Dataset Overview}
Table~\ref{tab:app_dataset_statistics}
summarizes the data. FakeSV contains 3,624 Chinese short videos collected from Douyin and
Kuaishou, including 1,810 fake and 1,814 real samples, with an average
duration of 39.88 seconds. FakeTT contains 1,991 English TikTok videos
associated with Snopes events, including 1,172 fake and 819 real samples,
with an average duration of 47.69 seconds. Following the original dataset
protocols, both datasets are evaluated with temporal and event-based
partitions \cite{qi2023fakesv,bu2024fakingrecipe}. The mechanism labels below are used only for training-time
auxiliary supervision and analysis, not at test time.

\begin{table}[!tbp]
\centering
\caption{Dataset statistics used in this work.}
\label{tab:app_dataset_statistics}
\scriptsize
\setlength{\tabcolsep}{3.8pt}
\resizebox{\columnwidth}{!}{%
\begin{tabular}{lrrrrl}
\toprule
Dataset & Total & Fake & Real & Avg. sec. & Language/platform \\
\midrule
FakeSV & 3,624 & 1,810 & 1,814 & 39.88 & Chinese; Douyin/Kuaishou \\
FakeTT & 1,991 & 1,172 & 819 & 47.69 & English; TikTok/Snopes \\
\bottomrule
\end{tabular}
}
\end{table}

\subsection{Coarse Event and Domain Annotation}
We augmented the original event identifiers with two coarser labels. The
\texttt{domain\_label} records one of nine broad domains (disaster, society,
health, culture, politics, science, education, finance, and military), while
\texttt{event\_keyword} gives a location- and time-independent event summary,
such as ``train-seat dispute,'' ``firefighter death,'' or ``traffic accident.''
FakeSV's original \texttt{keywords} field is treated as the fine-grained event
identifier; FakeTT uses its original \texttt{event} field for the same role.
Table~\ref{tab:app_event_label_counts} summarizes the hierarchy
\texttt{domain\_label} $\rightarrow$ \texttt{event\_keyword}
$\rightarrow$ \texttt{keywords/event} and the corresponding FakeSV label
cardinalities.

\paragraph{Prompt for FakeSV }
\begin{compactprompt}
Add two labels to every sample and output a new file. First, assign a
\texttt{domain\_label}, using categories such as disaster, society, health,
culture, politics, science, education, finance, and military. Second, assign
an \texttt{event\_keyword}. This keyword should summarize the general event
without a specific time or location; examples include ``train-seat dispute,''
``firefighter death,'' and ``traffic accident.'' The keyword will be used to
retrieve similar events, so it should be coarser than the existing
\texttt{keywords} field.
\end{compactprompt}

\paragraph{Prompt for FakeTT }
\begin{compactprompt}
Add two labels to every sample and output a new file. Assign a
\texttt{domain\_label} from broad domains such as disaster, society, health,
culture, politics, science, education, finance, and military. Assign an
\texttt{event\_keyword} that summarizes the general event without a specific
time or location. The keyword will be used to retrieve similar events and
should therefore be coarser than FakeTT's existing fine-grained
\texttt{event} field.
\end{compactprompt}

\begin{table}[!tbp]
\centering
\caption{FakeSV label hierarchy after augmentation.}
\label{tab:app_event_label_counts}
\scriptsize
\setlength{\tabcolsep}{3.5pt}
\resizebox{\columnwidth}{!}{%
\begin{tabular}{lrrrl}
\toprule
Field & Full & Train & Test & Examples \\
\midrule
\texttt{domain\_label} & 9 & 9 & 9 & disaster, society, health \\
\texttt{event\_keyword} & 361 & 319 & 139 & pandemic, factory fire, typhoon \\
\texttt{keywords} & 614 & 542 & 206 & Pope Francis dancing merengue \\
\bottomrule
\end{tabular}
}
\end{table}

\subsection{Manipulation-Type Annotation}
We used a GPT-5.6 Thinking configuration to annotate fake samples. The same
sample-wise evidence-verification template was used for FakeSV and FakeTT.
The model was instructed not to cluster samples before verification and not
to infer labels from general knowledge. It first extracted the event claim,
constructed multilingual search queries, searched each sample independently,
and retained an evidence match only when at least three of the following
attributes agreed: entity, event, location, time, and visual claim.

\paragraph{Manipulation-label prompt }

\begin{compactprompt}
\textbf{Role.} You are a misinformation-detection expert. Process the uploaded
JSONL file.

\textbf{Step 1.} Select all samples whose \texttt{annotation} is fake.

\textbf{Step 2.} Process every fake sample independently before any clustering.
Use \texttt{keywords} only as auxiliary information and rely mainly on
\texttt{title}, \texttt{description}, and \texttt{temporal\_evolution}. Produce
\texttt{sample\_id}, \texttt{event\_summary}, \texttt{key\_entities},
\texttt{key\_action}, \texttt{claimed\_time}, \texttt{claimed\_location},
\texttt{visual\_claim}, and \texttt{search\_queries}.

\textbf{Step 3.} Generate at least five Chinese search queries: the original
title plus year; the core description plus year; the most specific sentence
from \texttt{temporal\_evolution} plus year; entity + action + location + a
Chinese equivalent of ``debunk''; and entity + action + location + a Chinese
equivalent of ``rumor,'' ``false,'' or ``online claim.'' For overseas events,
also generate at least three English queries using ``fact check,'' ``false,''
and ``misleading'' or ``hoax.''

\textbf{Step 4.} Search every sample separately for at least two rounds: first
with the original wording and then with a rewritten entity--action--location--
year query. If both fail, use the most specific sentence from
\texttt{temporal\_evolution}. Use publication time only to identify the year and
allow the preceding and following year. Prioritize official notices,
debunking platforms, fact-checking sites, and verification reports from major
media. Do not judge from common knowledge.

\textbf{Step 5.} Accept an evidence match only when at least three of entity,
event, location, time, and visual claim agree. Mark partial matches as weak
evidence rather than forcing a conclusion.

\textbf{Step 6.} Add multi-label \texttt{fake\_type} annotations selected from:
temporal mismatch, spatial mismatch, entity mismatch, causal disorder, insufficient evidence, synthesis, fabricated or exaggerated facts and commonsense violation. Also add \texttt{fake\_explanation},
\texttt{evidence\_sources}, \texttt{evidence\_strength}, and
\texttt{attempted\_queries}.

\textbf{Step 7.} Output (i) \texttt{fake\_samples\_checked.jsonl},
(ii) \texttt{fake\_event\_clusters\_checked.csv} after sample-wise verification,
and (iii) \texttt{search\_log.csv}. Do not merge samples merely because their
keywords match, do not transfer one event cluster's conclusion to a different
event, and preserve unverified samples as ``insufficient evidence.''
\end{compactprompt}

Table~\ref{tab:app_fake_type_counts} lists the eight reported FakeSV base
labels. Because the annotation is multi-label, the total number of label
occurrences exceeds the number of fake samples.

\begin{table}[!tbp]
\centering
\caption{Reported FakeSV manipulation-label counts.}
\label{tab:app_fake_type_counts}
\scriptsize
\setlength{\tabcolsep}{4.0pt}
\resizebox{\columnwidth}{!}{%
\begin{tabular}{lrrr}
\toprule
Label & Full & Train & Test \\
\midrule
Insufficient evidence & 190 & 133 & 17 \\
Temporal mismatch & 341 & 223 & 80 \\
Location mismatch & 456 & 313 & 86 \\
Subject mismatch & 327 & 210 & 62 \\
Causal disorder & 192 & 143 & 35 \\
Post-processing/synthesis & 266 & 188 & 33 \\
Commonsense violation & 168 & 100 & 49 \\
Fabricated/exaggerated facts & 1,493 & 1,004 & 271 \\
\midrule
Total label occurrences & 3,433 & 2,314 & 633 \\
Fake samples & 1,810 & 1,233 & 304 \\
\bottomrule
\end{tabular}
}
\end{table}

\subsection{Detailed Analysis of the Introductory Empirical Finding}
\label{app:empirical_finding}
We define four mutually exclusive query--precedent relation levels. A query
has a \emph{same-event} precedent when the fine-grained event identifier
matches; a \emph{similar-event} precedent when
\texttt{event\_keyword} matches but the fine-grained event differs; a
\emph{same-topic} precedent when only \texttt{domain\_label} matches; and an
\emph{unrelated} precedent when none of these labels match. Each query is
compared with all other samples in the corresponding analysis set.

For each reference set, we report the dominant exact-label-combination ratio,
the entropy of exact manipulation-label combinations, the mean pairwise
multi-label Jaccard similarity within the reference set, the target--reference
Jaccard similarity, and the exact-type agreement produced by the reference
set. Groups with fewer than two samples are excluded from consistency
aggregation. For two multi-label sets $A$ and $B$, Jaccard similarity is
\begin{equation}
J(A,B)=\frac{|A\cap B|}{|A\cup B|}.
\end{equation}
A high dominant ratio and Jaccard score together with low entropy indicate
that a relation level provides a stable manipulation prior.

\begin{table}[!tbp]
\centering
\caption{Manipulation-type consistency by relation level on FakeSV.}
\label{tab:app_relation_consistency}
\scriptsize
\setlength{\tabcolsep}{3.2pt}
\resizebox{\columnwidth}{!}{%
\begin{tabular}{lrrrrrrrr}
\toprule
Relation & $n$ & Share & Avg. refs & Dominant & Entropy & Ref--ref $J$ & Target--ref $J$ & Exact agreement \\
\midrule
\multicolumn{9}{l}{\emph{All 3,624 samples; authentic samples are treated as an additional ``real'' type}}\\
Same event & 3531 & 97.43\% & 8.32 & 0.939 & 0.178 & 0.894 & 0.889 & 0.888 \\
Similar event & 49 & 1.35\% & 134.96 & 0.610 & 1.871 & 0.499 & 0.299 & 0.214 \\
Same topic & 44 & 1.21\% & 883.64 & 0.440 & 3.000 & 0.322 & 0.236 & 0.128 \\
Unrelated & 0 & 0.00\% & -- & -- & -- & -- & -- & -- \\
\midrule
\multicolumn{9}{l}{\emph{Only 1,810 fake samples}}\\
Same event & 1680 & 92.82\% & 6.94 & 0.986 & 0.039 & 0.976 & 0.975 & \textbf{0.973} \\
Similar event & 71 & 3.92\% & 74.80 & 0.420 & 2.491 & 0.461 & 0.327 & \textbf{0.117} \\
Same topic & 59 & 3.26\% & 474.03 & 0.247 & 3.628 & 0.364 & 0.321 & \textbf{0.106} \\
Unrelated & 0 & 0.00\% & -- & -- & -- & -- & -- & -- \\
\bottomrule
\end{tabular}}
\end{table}

Tables~\ref{tab:app_relation_consistency} and~\ref{tab:app_test_relation_coverage}
explain the observation summarized in the introduction.
Same-event precedents have near-deterministic mechanism consistency: their
exact agreement is 0.973, target--reference Jaccard is 0.975, and combination
entropy is only 0.039. Similar-event precedents retain partial mechanism
overlap but do not reliably preserve the complete manipulation pattern: exact
agreement falls to 0.117 and entropy rises to 2.491. Same-topic precedents are
still less specific, with 0.106 exact agreement and entropy 3.628. Thus,
semantic or topical proximity is not equivalent to either factual
transferability or exact mechanism transferability.

The temporal test-set coverage gives a complementary, less restrictive view.
Although a similar-event or same-topic reference set often contains at least
one overlapping label, the average target--reference Jaccard remains low. This
means that \textbf{weak precedents can provide a coarse candidate mechanism} but should
not overwrite query-specific entities, times, locations, or event facts.

\begin{table}[!tbp]
\centering
\caption{Reference availability on the FakeSV temporal test set. ``Exact available'' means that at least one reference has the target's exact label combination; ``any label'' means that at least one mechanism label overlaps.}
\label{tab:app_test_relation_coverage}
\scriptsize
\setlength{\tabcolsep}{4.2pt}
\resizebox{\columnwidth}{!}{%
\begin{tabular}{lrrrrr}
\toprule
Relation & $n$ & Share & Exact available & Any label available & Mean target--ref $J$ \\
\midrule
\multicolumn{6}{l}{\emph{All 542 test samples}}\\
Same event & 368 & 67.90\% & 359 (97.55\%) & 359 (97.55\%) & 0.9183 \\
Similar event & 115 & 21.22\% & 62 (53.91\%) & 108 (93.91\%) & 0.2790 \\
Same topic & 59 & 10.89\% & 49 (83.05\%) & 59 (100.00\%) & 0.2810 \\
Unrelated & 0 & 0.00\% & 0 & 0 & -- \\
\midrule
\multicolumn{6}{l}{\emph{Only 304 fake test samples}}\\
Same event & 190 & 62.50\% & 184 (96.84\%) & 184 (96.84\%) & 0.9314 \\
Similar event & 76 & 25.00\% & 26 (34.21\%) & 72 (94.74\%) & 0.1756 \\
Same topic & 38 & 12.50\% & 28 (73.68\%) & 38 (100.00\%) & 0.1661 \\
Unrelated & 0 & 0.00\% & 0 & 0 & -- \\
\bottomrule
\end{tabular}
}
\end{table}

Table~\ref{tab:app_truelens_relation_absolute} shows that reproduced
TrueLens depends strongly on event relation: Accuracy is 96.30\% for same-event
queries but drops to 87.30\% and 87.80\% for similar-event and same-topic
queries, respectively.

\begin{table}[!tbp]
\centering
\caption{Relation-stratified performance of reproduced TrueLens on the FakeSV temporal test set.}
\label{tab:app_truelens_relation_absolute}
\scriptsize
\setlength{\tabcolsep}{3.8pt}
\resizebox{\columnwidth}{!}{%
\begin{tabular}{lrrrrr}
\toprule
Relation & $n$ & ACC & M-F1 & M-P & M-R \\
\midrule
Same event & 368 & 0.9630 & 0.9643 & 0.9616 & 0.9674 \\
Similar event & 115 & 0.8730 & 0.9041 & 0.9014 & 0.9079 \\
Same topic & 59 & 0.8780 & 0.9093 & 0.8758 & 0.9474 \\
Overall & 542 & 0.9347 & 0.9422 & 0.9351 & 0.9500 \\
\bottomrule
\end{tabular}
}
\end{table}

Accordingly, Table~\ref{tab:app_permission_interpretation} maps same-event
evidence to factual transfer and mechanism guidance, similar-event evidence to
a weak mechanism prior, same-topic evidence to broad background only, and
unrelated or unsupported cases to an internal-evidence fallback. PRME does not
hard-code these symbolic labels at inference time; they motivate the Strong,
Weak, and No permissions, while the router assigns soft probabilities from
retrieval consistency scores.

\begin{table}[!tbp]
\centering
\caption{Empirically motivated evidence permissions.}
\label{tab:app_permission_interpretation}
\scriptsize
\setlength{\tabcolsep}{4pt}
\resizebox{\columnwidth}{!}{%
\begin{tabular}{lp{0.64\columnwidth}}
\toprule
Evidence relation & Permitted use \\
\midrule
Same event & Strong: factual interaction and mechanism prior \\
Similar event & Weak: mechanism-level guidance without fact injection \\
Same topic & Weak or No: background only, depending on support \\
Unrelated/unsupported & No: internal multimodal evidence only \\
\bottomrule
\end{tabular}
}
\end{table}

\section{Experimental Design Details}
\label{app:experimental_design}

\subsection{Baselines and Result Provenance}
We compare unimodal, conventional multimodal, retrieval-augmented, and
multi-expert detectors. Table~\ref{tab:app_baseline_descriptions} summarizes
the role of each baseline and the provenance of the reported numbers.
Each citation in the Method column refers to the original paper that introduced
the corresponding method or backbone. 

\subsection{Training Time and GPU Memory Consumption}
Training was conducted on a single NVIDIA L40S GPU with 48 GB of memory, taking 5.02 minutes for the training loop and 5.19 minutes end-to-end, with a peak allocated GPU memory usage of 19.97 GB and a peak reserved memory usage of 35.60 GB.

\begin{table}[!tbp]
\centering
\caption{Concise baseline descriptions and numerical sources.}
\label{tab:app_baseline_descriptions}
\scriptsize
\setlength{\tabcolsep}{3pt}
\resizebox{\columnwidth}{!}{%
\begin{tabular}{p{0.19\textwidth}p{0.50\textwidth}p{0.245\textwidth}}
\toprule
Method & Main idea & Result source \\
\midrule
BERT / ViT / Wav2Vec \cite{devlin2019bert,dosovitskiy2021vit,baevski2020wav2vec2} & Text-only, visual-only, and audio-only reference encoders. & Unified TrueLens protocol \\
\midrule
TikTec \cite{shang2021tiktok} & Detects COVID-19 misinformation in TikTok videos by jointly modeling caption-guided visual, audio, and textual cues. & Unified TrueLens protocol \\
FANVM \cite{choi2021topic} & Uses topic modeling and adversarial learning to obtain topic-agnostic fake-news video representations. & Unified TrueLens protocol \\
CAFE \cite{chen2022cafe} & Learns cross-modal ambiguity for multimodal fake-news detection. & Unified TrueLens protocol \\
SV-FEND \cite{qi2023fakesv} & Integrates short-video multimodal content and rich social context. & Unified TrueLens protocol \\
FakingRecipe \cite{bu2024fakingrecipe} & Models creative-process patterns used to construct short-video misinformation. & Unified TrueLens protocol \\
ExMRD \cite{hong2025real} & Performs explainable micro-video rumor detection through chain-of-thought clue reasoning. & Unified TrueLens protocol \\
TGFC-SVFN \cite{zong2025tgfc} & Uses text-guided fine-grained counterfactual inference. & Original paper \\
\midrule
SV-FEND-SNEED \cite{qi2023fakesv,qi2023need} & Augments SV-FEND with event-neighbor retrieval based on NEED. & Original paper \\
REAL \cite{li2025real} & Retrieves relevant real and fake videos and aligns the target with class-specific prototypes. & Unified TrueLens protocol \\
TrueLens \cite{chen2026truelens} & Gathers real and fake precedents and consolidates evidence at two levels. & Matched reproduction in our tables \\
\midrule
AMFNVD \cite{cheng2026amfnvd} & Uses an adaptive multi-gate mixture of experts and multi-branch joint loss to address feature-distribution and modality-contribution discrepancies. & Original paper \\
\bottomrule
\end{tabular}
}
\end{table}

\subsection{Reproducibility and Evaluation Protocol}
\label{app:implementation_details}
We retain TrueLens \cite{chen2026truelens} feature pipeline: each video is uniformly represented by 16 visual and audio segments. Text and
visual inputs are encoded by CN-CLIP-L14 on FakeSV and LongCLIP-L14 on FakeTT;
audio features are extracted by Wav2Vec and transcripts by Whisper. The
hidden size is 256, batch size is 32, learning rate is $5\times10^{-5}$,
weight decay is $5\times10^{-4}$, dropout is 0.30, and the maximum number of
epochs is 20. We optimize with AdamW and stop after five validation epochs
without improvement.

The default model uses nine experts (eight mechanism experts and one general
expert), three-layer MLP expert heads, $k=10$ retrieved precedents,
$(\tau_s,\tau_w)=(0.82,0.65)$, routing temperature $T_r=0.10$, and expert-gate
temperature $T_g=2.0$. The mechanism-loss and balance-loss weights are 0.1 and
0.01. The branch coefficients are $\lambda_{seen}=0.5$,
$\lambda_{weak}=1.0$, $\lambda_{no}=0.5$, and the general-expert fallback bias
is $\lambda_{common}=0.5$.

\paragraph{PCS/TSS coefficients.}
Default runs read the precomputed PCS/TSS values from the frozen training-only retrieval artifact. When routing scores must be recomputed for ablations that alter event-ID usage, Eq.~\eqref{eq:pcs} uses $(\gamma_t,\gamma_v,\gamma_a)=(0.30,0.58,0.12)$, while Eq.~\eqref{eq:tss} uses text/visual coefficients $(\beta_t,\beta_v)=(0.70,0.10)$ and the event coefficient $\beta_e$ for the same-event indicator. The $\beta_e=0$ ablation sets only that event coefficient to zero; when event IDs are disabled, the same-event indicator is identically zero. In all other cases, the frozen TSS is used verbatim.

All temporal results are averaged over seeds 2023--2027. Event results use
five event-isolated folds and are paired by fold with the reproduced TrueLens
baseline. FakeSV and FakeTT are trained independently. The precedent bank is
rebuilt for every seed or fold using training samples only; query self-matches
are removed, and no test sample or test-derived representation is inserted.
Every FakeSV temporal run evaluates the same 542 test videos; the event-fold
test sizes are 717, 725, 726, 727, and 729.

We report Accuracy (ACC), Macro-Precision (M-P), Macro-Recall (M-R), and
Macro-F1 (M-F1). For class set $\mathcal{Y}=\{0,1\}$,
\begin{equation}
\mathrm{M\mbox{-}F1}=\frac{1}{|\mathcal{Y}|}\sum_{c\in\mathcal{Y}}\mathrm{F1}_c,
\end{equation}
with M-P and M-R defined analogously. For paired statistical analysis, we
compute PRME minus TrueLens. The 95\% bootstrap interval exhaustively
enumerates all $5^5=3{,}125$ paired resamples. We additionally report
paired two-sided $t$-tests, Holm family-wise correction,
Benjamini--Hochberg false-discovery-rate correction, and an exact two-sided
sign-flip test. With five pairs, the minimum attainable exact two-sided
$p$-value is 0.0625.

\subsection{Implementation of Ablation Groups}
Unless explicitly changed, the encoders, optimizer, 20-epoch schedule, losses, data split, and retrieval bank are fixed. The default route uses $k=10$, $(\tau_s,\tau_w)=(0.82,0.65)$, $T_r=0.10$, mechanism-loss weight 0.1, balance-loss weight 0.01, and nine experts.

\paragraph{Permission-router controls.}
(1) \textbf{Uniform branch weights}: fixes $(p_s,p_w,p_n)=(1/3,1/3,1/3)$; (2) \textbf{Rolled weights}: cyclically shifts the learned route weights by one position in each batch while preserving their overall distribution; (3) \textbf{Strong branch only}, (4) \textbf{Weak branch only}, and (5) \textbf{No branch only}: use the corresponding one-hot routes; (6) \textbf{Hard relation routing}: takes the argmax of the original route; (7) \textbf{Random soft routing}: uses a deterministic video-ID/seed hash to generate a Dirichlet$(1,1,1)$ weight vector; and (8) \textbf{Random hard routing}: maps each video deterministically to one branch. These controls leave the branch representations and expert pool unchanged.

\paragraph{Score and target ablations.}
\textbf{$\beta_e=0$} removes the same-event term from TSS while retaining its
text/visual terms. \textbf{Authentic target $\mathbf{0}$} replaces the default
all-one mechanism-affinity target for authentic samples with an all-zero
vector; fake-sample targets and all other components are unchanged.

\paragraph{Alternative transfer and aggregation controls.}
(1) \textbf{Weak-Fact} tests whether Weak evidence should directly inherit the Strong branch's fact-enhanced representation. It changes only the Weak branch input, internal mechanism prediction, and expert input from $z_{base}$ to $z_{seen}$; the learned route, Weak Top-$k$ mechanism prior, Strong/No branches, expert pool, and losses remain fixed. (2) \textbf{Continuous Reliability MoE} only has one branch. It tests whether three condition-specific computations can be replaced by one continuously interpolated computation. It forms
\begin{align}
 z_{cont} &= p_s z_{seen}+(1-p_s)z_{base},\\
 r_{cont} &= p_s\lambda_{seen}r_s+p_w\lambda_{weak}r_w.
\end{align}
and only invokes the nine-expert MoE once. In contrast, Full PRME computes Strong, Weak, and No branch outputs independently and combines their logits at the end.

\paragraph{Modality controls.}
(1) \textbf{Text only}, (2) \textbf{Image only}, (3) \textbf{Audio only}, (4) \textbf{Text + image}, (5) \textbf{Text + audio}, and (6) \textbf{Image + audio} retain the named modality subsets. For each variant, all other modalities are removed from both the model input and the retrieval/router computation, a train-only evidence bank is rebuilt, the text/image/audio retrieval weights are renormalized, and PCS/TSS are recomputed from the available modalities. The same-event term is used only when text remains; audio-only TSS falls back to audio similarity. Thus, these experiments measure the behavior of the complete system under missing modalities and may also alter the route distribution.

\paragraph{Expert-input control.}
(1) \textbf{Without Strong feature enhancement}: replaces the Top-1 cross-attended $z_{seen}$ with $z_{base}$ while keeping the Strong route and prior.

\paragraph{External-prior controls.}
(1) \textbf{Without Strong external prior}: zeros only the Strong mechanism prior; (2) \textbf{Without Weak external prior}: zeros only the Weak mechanism prior; and (3) \textbf{Without all external priors}: zeros both priors while preserving Strong feature enhancement.

\paragraph{Internal-mechanism-cue controls.}
(1) \textbf{Without Strong internal cue}: zeros only the Strong branch's mechanism logits; (2) \textbf{Without Weak internal cue}: zeros only the Weak branch's mechanism logits; (3) \textbf{Without No-route internal cue}: zeros only the No-route branch's mechanism logits; (4) \textbf{Without all internal mechanism cues}: zeros all three branch-specific mechanism logits.

\paragraph{Fallback control.}
(1) \textbf{Without fallback control}: removes the additional general-expert preference on the No route while retaining the same expert pool and all other gate terms.

\paragraph{Generic-gate control.}
(1) \textbf{Mechanism-agnostic MoE}: retains the nine-expert structure but removes the external priors and mechanism-label supervision, providing a capacity-matched test of semantic expert gating.

\paragraph{Loss controls.}
(1) \textbf{Without mechanism supervision}: removes the auxiliary mechanism-label loss; and (2) \textbf{Without expert-balance loss}: removes the expert-balance regularizer while leaving the architecture unchanged.

\paragraph{Expert-architecture controls.}
(1) \textbf{One-layer MLP}, (2) \textbf{Two-layer MLP}, (3) \textbf{Three-layer MLP (default)}, and (4) \textbf{Four-layer MLP}: change only the number of linear layers inside each expert; (5) \textbf{Transformer expert}: replaces each MLP expert with a Transformer-based expert while retaining the surrounding routing and gating modules.

\paragraph{Number-of-experts controls.}
(1) \textbf{One expert (same architecture)}: keeps one original three-layer expert; (2) \textbf{One expert (parameter matched)}: widens a shared three-layer MLP to approximate the parameter count of the full pool; (3) \textbf{Four merged-mechanism experts}: merges mechanism pairs; (4) \textbf{Eight experts, no general expert}: deletes the general expert; (5) \textbf{Nine experts (default)}: retains the complete pool; and (6) \textbf{Twelve experts}: adds three potential experts.

\paragraph{Module-composition controls.}
(1) \textbf{Internal classifier only}: removes all retrieval paths and the mechanism-aware expert pool; (2) \textbf{Three paths + single head}: retains the three evidence paths but replaces the expert pool with one classification head; (3) \textbf{Unified evidence + mechanism MoE}: unifies the evidence representation before mechanism-aware gating; and (4) \textbf{Three paths + mechanism MoE}: is the complete PRME composition.

\paragraph{Parameter-matched controls.}
(1) \textbf{Single internal branch (parameter matched)} retains only an internal-evidence classifier and increases its capacity to match the full model; (2) \textbf{Deep MLP without paths/experts} and (3) \textbf{Wide MLP without paths/experts} remove retrieval paths and experts and match the parameter scale with ordinary deep or wide classifiers, respectively.
\section{FakeSV Data Analysis}
\label{app:fakesv_analysis}
\subsection{Complete FakeSV Main Results}
Table~\ref{tab:main_comparison} reports the compact ACC/Macro-F1 comparison for both datasets. Table~\ref{tab:app_full_fakesv} restores Macro-Precision and Macro-Recall for FakeSV under both evaluation protocols.

\begin{table}[!tbp]
\centering
\caption{Complete comparison on FakeSV under temporal and event splits (\%). $\dagger$: unified results reported by TrueLens; $\ddagger$: original paper; $\ast$: matched reproduction. FakeSV-VLM does not report event-split results.}
\label{tab:app_full_fakesv}
\setlength{\tabcolsep}{3.0pt}
\scriptsize
\renewcommand{\arraystretch}{0.88}
\resizebox{\columnwidth}{!}{%
\begin{tabular}{lcccccccc}
\toprule
& \multicolumn{4}{c}{Temporal} & \multicolumn{4}{c}{Event} \\
\cmidrule(lr){2-5}\cmidrule(lr){6-9}
Method & ACC & M-F1 & M-P & M-R & ACC & M-F1 & M-P & M-R \\
\midrule
\multicolumn{9}{l}{\emph{Unimodal}}\\
BERT$^{\dagger}$ &77.43&77.40&77.03&77.69&75.83&75.42&76.01&76.03\\
ViT$^{\dagger}$ &71.34&71.04&70.57&71.71&72.94&72.90&72.97&72.01\\
Wav2Vec$^{\dagger}$ &69.58&68.95&69.32&69.01&62.94&62.90&63.00&62.96\\
\midrule
\multicolumn{9}{l}{\emph{Conventional multimodal}}\\
TikTec$^{\dagger}$ &72.21&72.03&72.02&72.49&60.59&60.01&60.42&59.49\\
FANVM$^{\dagger}$ &78.89&78.41&78.99&79.01&76.54&76.49&76.53&76.52\\
CAFE$^{\dagger}$ &71.99&71.01&71.54&71.29&75.23&75.01&75.20&75.29\\
SV-FEND$^{\dagger}$ &80.83&80.34&80.23&80.69&78.81&78.80&78.54&78.68\\
FakingRecipe$^{\dagger}$ &85.01&85.00&84.99&85.05&80.53&80.52&80.54&80.61\\
ExMRD$^{\dagger}$ &86.34&85.99&86.12&86.50&79.90&79.06&79.35&79.09\\
TGFC-SVFN$^{\ddagger}$ &91.99&91.50&92.93&90.68&81.73&81.66&81.80&81.68\\
\midrule
\multicolumn{9}{l}{\emph{Retrieval-augmented}}\\
SV-FEND-SNEED$^{\ddagger}$ &82.66&81.67&84.65&81.03&76.48&76.06&78.22&76.46\\
REAL$^{\dagger}$ &77.49&77.44&77.12&78.10&73.00&73.04&73.13&73.06\\
TrueLens (reproduced)$^{\ast}$ &\underline{93.47}&\underline{93.35}&\underline{93.54}&\underline{93.26}&\underline{88.44}&\underline{88.43}&\underline{88.57}&\underline{88.44}\\
\midrule
\multicolumn{9}{l}{\emph{Multi-expert detector}}\\
AMFNVD$^{\ddagger}$ &87.26&87.00&--&--&--&--&--&--\\
\midrule
\textbf{PRME (ours)} &\textbf{94.21}&\textbf{94.10}&\textbf{94.25}&\textbf{94.00}&\textbf{90.97}&\textbf{90.97}&\textbf{91.06}&\textbf{90.98}\\
\bottomrule
\end{tabular}}
\end{table}

\subsection{Complete FakeSV Ablations}
Tables~\ref{tab:app_route_modality}, \ref{tab:app_gating_losses}, and \ref{tab:app_capacity} provide the complete routing, modality, evidence-channel, gating, loss, architecture, and capacity controls summarized in the main paper.

\begin{table}[!tbp]
\centering
\caption{Routing and modality ablations on FakeSV. Values are Macro-F1 mean $\pm$ standard deviation (\%). Parentheses show the change from the full model.}
\label{tab:app_route_modality}
\scriptsize
\setlength{\tabcolsep}{4pt}
\resizebox{\columnwidth}{!}{%
\begin{tabular}{llcc}
\toprule
Category & Variant & Temporal & Event \\
\midrule
\multirow{10}{*}{Routing}
& Uniform branch weights & $93.859\pm0.466$ ($-0.244$) & $90.666\pm1.786$ ($-0.302$) \\
& Rolled weights & $93.433\pm0.632$ ($-0.670$) & $90.804\pm1.686$ ($-0.165$) \\
& Strong branch only & $93.802\pm0.456$ ($-0.302$) & $90.386\pm1.724$ ($-0.583$) \\
& Weak branch only & $92.900\pm0.294$ ($-1.203$) & $90.525\pm1.910$ ($-0.443$) \\
& No branch only & $93.383\pm0.541$ ($-0.720$) & $90.852\pm1.628$ ($-0.116$) \\
& Weak-Fact & $93.692\pm0.207$ ($-0.411$) & $90.995\pm1.434$ ($+0.027$) \\
& Continuous Reliability MoE & $93.778\pm0.565$ ($-0.325$) & $90.743\pm1.609$ ($-0.225$) \\
& Hard relation routing & $93.582\pm0.619$ ($-0.521$) & $90.768\pm1.685$ ($-0.200$) \\
& Random soft routing & $93.774\pm0.281$ ($-0.329$) & $90.637\pm1.449$ ($-0.331$) \\
& Random hard routing & $93.445\pm0.452$ ($-0.658$) & $91.168\pm1.458$ ($+0.200$) \\
\midrule
\multirow{6}{*}{Modalities}
& Text only & $92.580\pm0.430$ ($-1.523$) & $89.424\pm1.467$ ($-1.544$) \\
& Image only & $82.368\pm0.623$ ($-11.735$) & $78.463\pm2.076$ ($-12.505$) \\
& Audio only & $67.321\pm0.641$ ($-26.782$) & $64.026\pm1.737$ ($-26.942$) \\
& Text + image & $93.238\pm0.389$ ($-0.865$) & $90.858\pm1.494$ ($-0.110$) \\
& Text + audio & $92.834\pm0.231$ ($-1.269$) & $89.330\pm1.393$ ($-1.638$) \\
& Image + audio & $82.955\pm0.496$ ($-11.148$) & $77.760\pm2.073$ ($-13.208$) \\
\midrule
Full & PRME & $\mathbf{94.103\pm0.513}$ & $\mathbf{90.968\pm1.641}$ \\
\bottomrule
\end{tabular}
}
\end{table}

\subsection{Alternative Transfer and Single-Pass Aggregation}
Table~\ref{tab:app_p02_p03} reports metrics not shown in the main paper for Weak-Fact and Continuous Reliability MoE. These controls separate two questions: whether Weak evidence should be promoted to fact-level feature transfer, and whether reliability can be compressed into one interpolated representation before expert reasoning.

\begin{table}[!tbp]
\centering
\caption{Detailed results for Weak-Fact and Continuous Reliability MoE on FakeSV. Values are mean $\pm$ standard deviation (\%). The final column is the mean predicted probability of the fake class.}
\label{tab:app_p02_p03}
\scriptsize
\setlength{\tabcolsep}{4.0pt}
\resizebox{\linewidth}{!}{%
\begin{tabular}{llrrrrr}
\toprule
Variant & Split & ACC & M-F1 & M-P & M-R & $\mathbb{E}[p(y=\mathrm{fake})]$ \\
\midrule
Weak-Fact & Temporal & $93.801\pm0.210$ & $93.692\pm0.207$ & $93.834\pm0.332$ & $93.598\pm0.222$ & $0.5703\pm0.0136$ \\
Continuous Reliability MoE & Temporal & $93.875\pm0.560$ & $93.778\pm0.565$ & $93.818\pm0.602$ & $93.746\pm0.540$ & $0.5625\pm0.0071$ \\
Weak-Fact & Event 5-fold & $91.002\pm1.437$ & $90.995\pm1.434$ & $91.157\pm1.501$ & $91.010\pm1.418$ & $0.4843\pm0.0265$ \\
Continuous Reliability MoE & Event 5-fold & $90.754\pm1.604$ & $90.743\pm1.609$ & $90.931\pm1.513$ & $90.759\pm1.590$ & $0.4740\pm0.0157$ \\
\bottomrule
\end{tabular}%
}
\end{table}

As shown in Table~\ref{tab:app_p02_p03}, on the temporal split, Weak-Fact and Continuous Reliability MoE are 0.411 and 0.325 M-F1 points below Full PRME. Weak evidence therefore appears more useful as a mechanism prior than as permission for direct fact-level feature transfer. Likewise, compressing reliability into one interpolated representation does not fully replace condition-specific expert computation followed by logit-level fusion. On the event split, Weak-Fact is 0.027 points above Full PRME, which is negligible relative to the 1.434-point across-fold standard deviation and the 3.65\% Weak-route share. We consequently treat it as statistically indistinguishable rather than as an improvement. Continuous Reliability MoE remains 0.225 points below the full model.

\begin{table}[!tbp]
\centering
\caption{Expert inputs, gates, and losses on FakeSV. Values are Macro-F1 mean $\pm$ standard deviation (\%).}
\label{tab:app_gating_losses}
\scriptsize
\setlength{\tabcolsep}{4pt}
\resizebox{\columnwidth}{!}{%
\begin{tabular}{llcc}
\toprule
Category & Variant & Temporal & Event \\
\midrule
Expert input & Without Strong feature enhancement & $93.133\pm0.236$ & $91.107\pm1.743$ \\
\midrule
\multirow{3}{*}{External priors}
& Without Strong external prior & $93.640\pm0.487$ & $90.745\pm2.043$ \\
& Without Weak external prior & $93.895\pm0.488$ & $90.991\pm2.056$ \\
& Without all external priors & $93.615\pm0.191$ & $90.878\pm2.129$ \\
\midrule
\multirow{4}{*}{Internal mechanism cues}
& Without Strong internal cue & $93.335\pm0.411$ & $90.720\pm1.798$ \\
& Without Weak internal cue & $93.454\pm0.485$ & $90.530\pm1.309$ \\
& Without No-route internal cue & $93.603\pm0.573$ & $90.774\pm1.381$ \\
& Without all internal mechanism cues & $93.553\pm0.554$ & $90.948\pm1.496$ \\
\midrule
Generic gate & Mechanism-agnostic MoE & $93.349\pm0.165$ & $90.685\pm1.876$ \\
\midrule
\multirow{2}{*}{Losses}
& Without mechanism supervision & $93.721\pm0.746$ & $90.748\pm1.406$ \\
& Without expert-balance loss & $93.795\pm0.360$ & $90.968\pm1.808$ \\
\midrule
Full & PRME & $\mathbf{94.103\pm0.513}$ & $\mathbf{90.968\pm1.641}$ \\
\bottomrule
\end{tabular}
}
\end{table}

\begin{table}[!tbp]
\centering
\caption{Expert architecture, expert number, and capacity controls on FakeSV (Macro-F1, \%).}
\label{tab:app_capacity}
\footnotesize
\setlength{\tabcolsep}{3.0pt}
\renewcommand{\arraystretch}{0.90}
\resizebox{\columnwidth}{!}{%
\begin{tabular}{lcc}
\toprule
Variant & Temporal & Event \\
\midrule
\multicolumn{3}{l}{\emph{Expert architecture}}\\
One-layer MLP & $93.292\pm0.447$ & $91.248\pm1.093$ \\
Two-layer MLP & $93.342\pm0.350$ & $90.859\pm1.381$ \\
Three-layer MLP (default) & $94.103\pm0.513$ & $90.968\pm1.641$ \\
Four-layer MLP & $93.771\pm0.341$ & $90.358\pm1.768$ \\
Transformer expert & $93.464\pm0.306$ & $90.445\pm1.654$ \\
\midrule
\multicolumn{3}{l}{\emph{Number of experts}}\\
One expert (same architecture) & $93.436\pm0.710$ & $90.387\pm1.554$ \\
One expert (parameter matched) & $93.438\pm0.181$ & $90.245\pm1.680$ \\
Four merged-mechanism experts & $93.434\pm0.288$ & $90.360\pm1.643$ \\
Eight experts, no general expert & $94.018\pm0.235$ & $90.422\pm2.040$ \\
Nine experts (default) & $94.103\pm0.513$ & $90.968\pm1.641$ \\
Twelve experts & $93.453\pm0.591$ & $90.449\pm1.257$ \\
\midrule
\multicolumn{3}{l}{\emph{Module composition}}\\
Internal classifier only & $93.136\pm0.312$ & $90.666\pm1.403$ \\
Three paths + single head & $93.647\pm0.514$ & $90.751\pm1.488$ \\
Unified evidence + mechanism MoE & $93.735\pm0.159$ & $90.448\pm1.157$ \\
Three paths + mechanism MoE & $94.103\pm0.513$ & $90.968\pm1.641$ \\
\midrule
\multicolumn{3}{l}{\emph{Parameter-matched controls}}\\
Deep MLP without paths/experts & $93.358\pm0.447$ & $90.308\pm1.714$ \\
Wide MLP without paths/experts & $92.864\pm0.618$ & $90.129\pm1.940$ \\
\bottomrule
\end{tabular}}
\end{table}

\subsection{Modality Removal Also Changes the Evidence Regime}
The modality experiments rebuild retrieval and recompute PCS/TSS, so they are end-to-end missing-modality tests rather than classifier-only feature masks. Table~\ref{tab:app_modality_routes} makes the resulting route shift explicit for representative variants.

\begin{table}[!tbp]
\centering
\caption{Argmax route distribution (\%) after representative modality removal on FakeSV.}
\label{tab:app_modality_routes}
\scriptsize
\setlength{\tabcolsep}{2.8pt}
\renewcommand{\arraystretch}{0.92}
\resizebox{\columnwidth}{!}{%
\begin{tabular}{llrrr}
\toprule
Split & Modalities & Strong & Weak & No \\
\midrule
Temporal & Text & 61.44 & 13.28 & 25.28 \\
Temporal & Image & 13.65 & 45.39 & 40.96 \\
Temporal & Audio & 100.00 & 0.00 & 0.00 \\
Temporal & Text + image & 13.47 & 51.66 & 34.87 \\
\midrule
Event & Text & 42.62 & 0.00 & 57.38 \\
Event & Image & 7.78 & 49.90 & 42.32 \\
Event & Audio & 100.00 & 0.00 & 0.00 \\
Event & Text + image & 8.15 & 5.41 & 86.44 \\
\bottomrule
\end{tabular}
}
\end{table}

\begin{table}[!tbp]
\centering
\caption{Argmax route proportions and mean route entropy for representative FakeSV routing controls.}
\label{tab:app_route_distribution}
\scriptsize
\setlength{\tabcolsep}{2.4pt}
\renewcommand{\arraystretch}{0.92}
\resizebox{\columnwidth}{!}{%
\begin{tabular}{llrrrr}
\toprule
Split & Routing & Strong & Weak & No & Entropy \\
\midrule
Temporal & Full relation route & 15.13 & 47.97 & 36.90 & 0.844 \\
Temporal & Random soft & 34.02 & 32.55 & 33.43 & 0.837 \\
Temporal & Random hard & 33.80 & 34.28 & 31.92 & 0.000 \\
\midrule
Event & Full relation route & 10.60 & 3.65 & 85.75 & 0.950 \\
Event & Random soft & 33.67 & 32.50 & 33.83 & 0.834 \\
Event & Random hard & 33.11 & 33.89 & 33.00 & 0.000 \\
\bottomrule
\end{tabular}}
\end{table}

As shown in Table~\ref{tab:app_modality_routes}, audio-only sends every sample to Strong, showing that PCS/TSS scales and the meaning of fixed thresholds change after removing modalities. The reported modality ablations therefore quantify the performance of the complete pipeline when modalities are unavailable; they do not isolate pure classifier-side information gain. A stricter attribution study would either freeze the full-model route weights or recalibrate thresholds inside the training data for every modality subset.

\subsection{Route-Distribution Diagnostics}
Table~\ref{tab:app_route_distribution} reports route proportions and entropy for the learned and randomized controls.

Table~\ref{tab:app_route_distribution} shows that event isolation changes the evidence regime rather than merely lowering accuracy: the learned router assigns 85.75\% of samples to the No route and only 3.65\% to Weak. Random hard routing forces near-uniform branch usage and can achieve a similar mean M-F1, but Table~\ref{tab:app_calibration} shows that it is markedly less calibrated. This distinction motivates evaluating route behavior and probability quality together.

\subsection{Relation-Stratified Paired Audit}
The temporal relation file covers all 542 test videos without overlap: 368 same-event, 115 similar-event, and 59 same-topic cases. No unrelated case remains under the retrieval taxonomy, so a complete monotonic trend across four relation levels cannot be tested. Table~\ref{tab:app_relation_audit} reports paired Accuracy differences using the same five seeds for PRME and TrueLens.

\begin{table}[!tbp]
\centering
\caption{Relation-stratified paired Accuracy on FakeSV temporal data. Differences are PRME minus reproduced TrueLens (percentage points).}
\label{tab:app_relation_audit}
\scriptsize
\setlength{\tabcolsep}{2.2pt}
\renewcommand{\arraystretch}{0.92}
\resizebox{\columnwidth}{!}{%
\begin{tabular}{lrrlrr}
\toprule
Relation & $n$ & Real/Fake & Mean difference [95\% CI] & Paired $t$ $p$ & Sign-flip $p$ \\
\midrule
Same event & 368 & 178/190 & $-0.16\;[-0.65,+0.33]$ & .591 & .750 \\
Similar event & 115 & 39/76 & $+1.22\;[-0.17,+2.61]$ & .226 & .250 \\
Same topic & 59 & 21/38 & $+5.42\;[+3.73,+7.12]$ & .0054 & .0625 \\
\bottomrule
\end{tabular}}
\end{table}

As reported in Table~\ref{tab:app_relation_audit}, the same-topic effect is positive for all five seeds, but the subset contains only 59 videos and the exact two-sided test cannot fall below 0.0625 with five pairs. The similar-event confidence interval crosses zero. We therefore present this analysis as evidence localization rather than a confirmatory monotonicity claim. It also resolves a metric inconsistency in an earlier draft: the reproducible paired Accuracy gains are $+1.22$ and $+5.42$ points for similar-event and same-topic cases; the previously noted $+4.78$ value corresponds to Macro-Precision, not Accuracy.

\subsection{Hyperparameter Sensitivity}
\begin{figure}[!tbp]
\centering
\begin{minipage}[t]{0.485\textwidth}
\centering
\includegraphics[width=\linewidth]{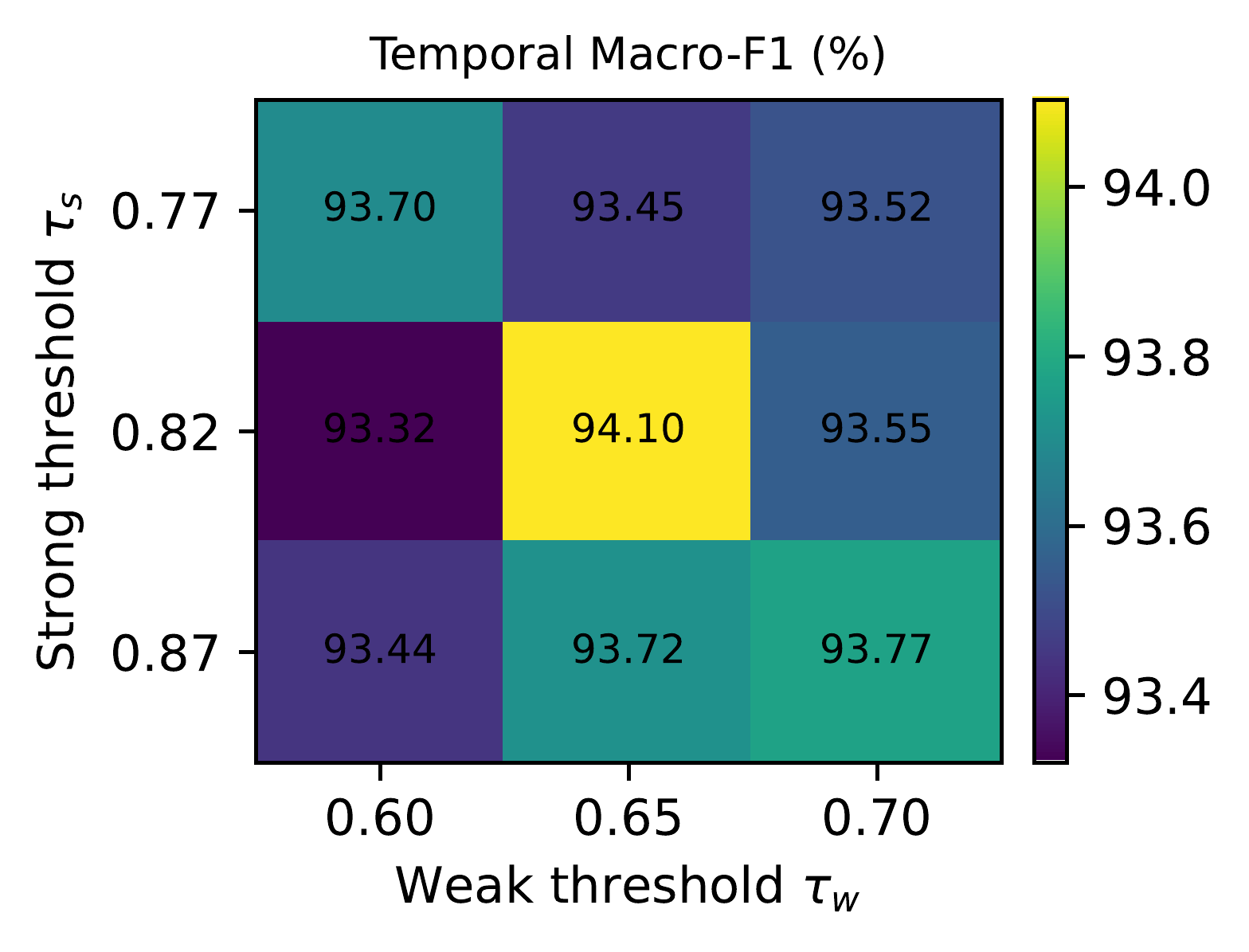}\\[-2pt]
{\scriptsize (a) Temporal split}
\end{minipage}\hfill
\begin{minipage}[t]{0.485\textwidth}
\centering
\includegraphics[width=\linewidth]{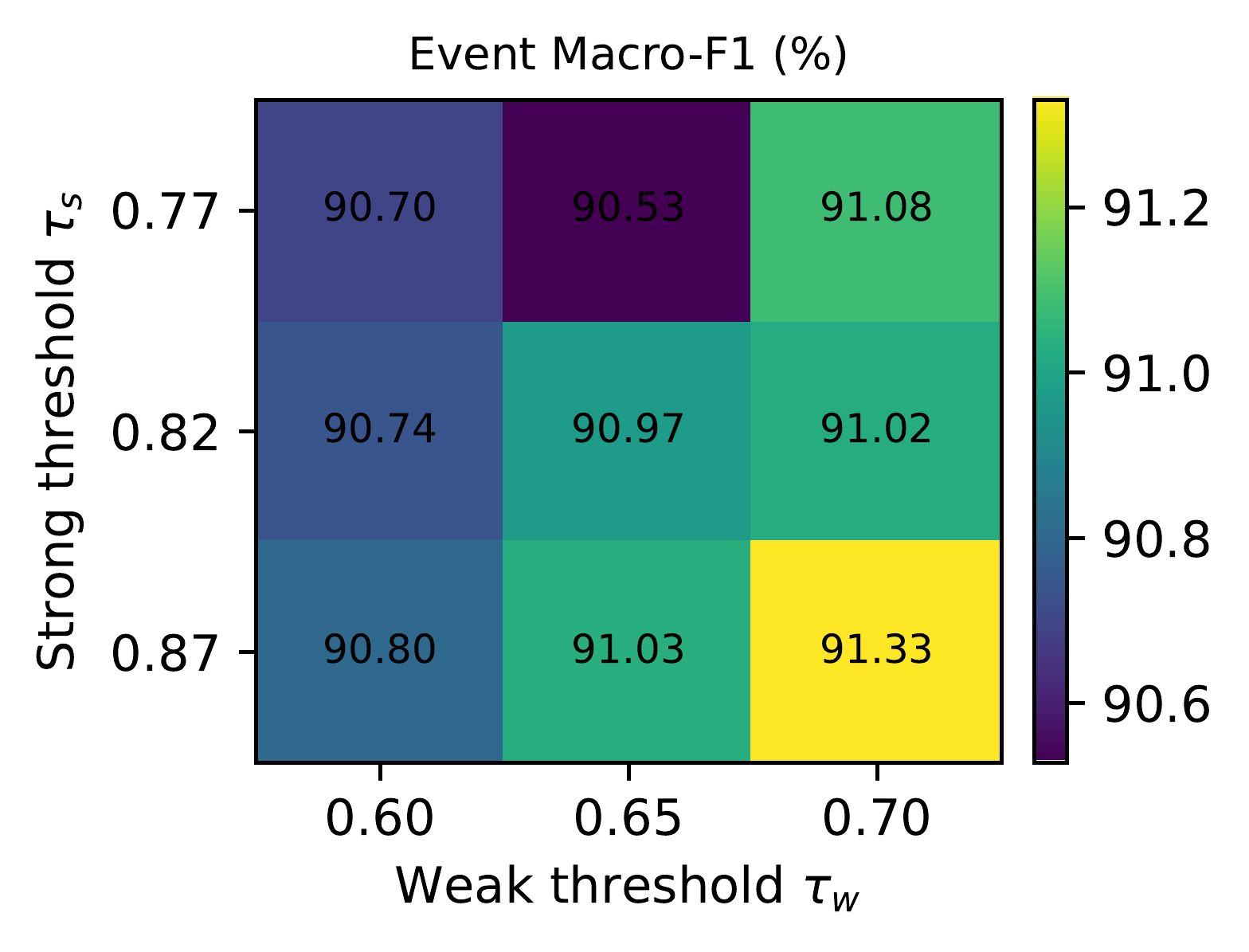}\\[-2pt]
{\scriptsize (b) Event split}
\end{minipage}
\caption{Strong/Weak threshold sensitivity on FakeSV. The default
$(0.82,0.65)$ is best temporally; several higher-threshold settings remain
competitive on the event split within across-fold variation.}
\label{fig:app_threshold_sensitivity}
\end{figure}

Table~\ref{tab:app_threshold_grid} and Figure~\ref{fig:app_threshold_sensitivity}
report the Strong/Weak threshold sweep, while Table~\ref{tab:app_hparams} and
Figure~\ref{fig:retrieval_sensitivity} in the main paper reports routing-temperature and
retrieval-size sensitivity.

\begin{table}[!tbp]
\centering
\caption{Exact threshold-grid results on FakeSV (Macro-F1 mean $\pm$ standard deviation, \%).}
\label{tab:app_threshold_grid}
\scriptsize
\setlength{\tabcolsep}{2.7pt}
\renewcommand{\arraystretch}{0.92}
\resizebox{\columnwidth}{!}{%
\begin{tabular}{rrcc}
\toprule
$\tau_s$ & $\tau_w$ & Temporal & Event \\
\midrule
0.77 & 0.60 & $93.697\pm0.215$ & $90.696\pm1.546$ \\
0.77 & 0.65 & $93.454\pm0.458$ & $90.528\pm1.963$ \\
0.77 & 0.70 & $93.520\pm0.816$ & $91.080\pm1.690$ \\
0.82 & 0.60 & $93.320\pm0.354$ & $90.742\pm1.498$ \\
0.82 & 0.65 & $\mathbf{94.103\pm0.513}$ & $90.968\pm1.641$ \\
0.82 & 0.70 & $93.553\pm0.652$ & $91.023\pm2.153$ \\
0.87 & 0.60 & $93.441\pm0.445$ & $90.802\pm1.261$ \\
0.87 & 0.65 & $93.715\pm0.351$ & $91.030\pm1.120$ \\
0.87 & 0.70 & $93.770\pm0.842$ & $\mathbf{91.330\pm1.614}$ \\
\bottomrule
\end{tabular}
}
\end{table}

\begin{table}[!tbp]
\centering
\caption{Routing-temperature and Top-$k$ sensitivity on FakeSV (Macro-F1, \%).}
\label{tab:app_hparams}
\scriptsize
\setlength{\tabcolsep}{3.0pt}
\renewcommand{\arraystretch}{0.92}
\resizebox{\columnwidth}{!}{%
\begin{tabular}{lcc}
\toprule
Configuration & Temporal & Event \\
\midrule
$T_r=0.03$ & 93.272 & 90.857 \\
$T_r=0.05$ & 93.608 & 91.050 \\
$T_r=0.10$ (default) & 94.103 & 90.968 \\
$T_r=0.20$ & 93.919 & 90.668 \\
\midrule
$k=1$ & 93.400 & 90.858 \\
$k=5$ & 93.546 & 90.803 \\
$k=10$ (default) & 94.103 & 90.968 \\
$k=20$ & 93.659 & 91.304 \\
\bottomrule
\end{tabular}
}
\end{table}

\begin{table}[!tbp]
\centering
\caption{Classification and calibration diagnostics on FakeSV. ECE, Brier score, and NLL are lower-is-better.}
\label{tab:app_calibration}
\scriptsize
\setlength{\tabcolsep}{2.0pt}
\renewcommand{\arraystretch}{0.92}
\resizebox{\columnwidth}{!}{%
\begin{tabular}{llrrrr}
\toprule
Split & Configuration & M-F1 & ECE & Brier & NLL \\
\midrule
Temporal & Full relation routing & 94.103 & 0.034 & 0.052 & 0.241 \\
Temporal & Random soft routing & 93.774 & 0.053 & 0.057 & 0.351 \\
Temporal & Random hard routing & 93.445 & 0.050 & 0.059 & 0.298 \\
\midrule
Event & Full relation routing & 90.968 & 0.051 & 0.074 & 0.311 \\
Event & Random soft routing & 90.637 & 0.053 & 0.078 & 0.383 \\
Event & Random hard routing & 91.168 & 0.067 & 0.079 & 0.408 \\
Event & $(\tau_s,\tau_w)=(0.87,0.70)$ & 91.330 & 0.060 & 0.078 & 0.408 \\
Event & $k=20$ & 91.304 & 0.054 & 0.074 & 0.340 \\
\bottomrule
\end{tabular}}
\end{table}

As shown in Table~\ref{tab:app_threshold_grid} and Figure~\ref{fig:app_threshold_sensitivity}, the temporal-validation default is the best temporal configuration in the grid. The post-hoc event maximum at $(0.87,0.70)$ routes 96.93\% of samples to No, compared with 85.75\% under the default, suggesting that unseen events may benefit from a more conservative evidence-acceptance policy. Because this setting is identified on event test folds and its 0.361-point gain is below the fold standard deviation, it is not used to replace the unified default.

Table~\ref{tab:app_hparams} and Figure~\ref{fig:retrieval_sensitivity} in the main paper show that the model is not highly sensitive within the tested region. The default configuration is selected using the temporal validation protocol and is retained for all reported experiments; event-test means are not used for post-hoc hyperparameter selection. The event split sometimes favors higher thresholds or a larger candidate set, but these gains are smaller than the across-fold standard deviation.

\subsection{Calibration and Routing Diagnostics}
Table~\ref{tab:app_calibration} compares classification quality with ECE, Brier score, and NLL.

Random hard routing can match or slightly exceed the mean event-split M-F1 while producing substantially worse ECE and NLL. This result motivates reporting calibration together with classification performance: a route that occasionally chooses an incompatible evidence path may remain accurate on average but become overconfident when it fails.

\subsection{Paired Statistical Results}
Table~\ref{tab:app_paired} reports the full family of 16 paired hypotheses: two datasets, two splits, and four aggregate metrics. Runs are paired by seed for temporal evaluation and by fold for event evaluation. Confidence intervals exhaustively enumerate all $5^5=3{,}125$ paired bootstrap resamples.

\begin{table}[!tbp]
\centering
\caption{Paired PRME--TrueLens differences. Differences are percentage points; intervals are paired-bootstrap 95\% CIs. Holm correction controls family-wise error across all 16 hypotheses, and BH controls false discovery rate.}
\label{tab:app_paired}
\scriptsize
\setlength{\tabcolsep}{3.4pt}
\resizebox{\columnwidth}{!}{%
\begin{tabular}{lllrrrr}
\toprule
Dataset & Split & Metric & Mean difference [95\% CI] & Raw $p$ & Holm $p$ & BH $q$ \\
\midrule
FakeSV & Event & ACC & $+2.53\;[+1.44,+3.63]$ & .0152 & .2122 & .0498 \\
FakeSV & Event & M-F1 & $+2.54\;[+1.43,+3.65]$ & .0156 & .2122 & .0498 \\
FakeSV & Event & M-P & $+2.48\;[+1.53,+3.43]$ & .0098 & .1469 & .0498 \\
FakeSV & Event & M-R & $+2.53\;[+1.44,+3.63]$ & .0152 & .2122 & .0498 \\
FakeSV & Temporal & ACC & $+0.74\;[+0.33,+1.07]$ & .0247 & .2471 & .0565 \\
FakeSV & Temporal & M-F1 & $+0.75\;[+0.36,+1.07]$ & .0202 & .2224 & .0539 \\
FakeSV & Temporal & M-P & $+0.71\;[+0.04,+1.23]$ & .1010 & .6058 & .1469 \\
FakeSV & Temporal & M-R & $+0.74\;[+0.48,+0.98]$ & .0070 & .1123 & .0498 \\
\midrule
FakeTT & Event & ACC & $-0.25\;[-1.51,+1.01]$ & .7454 & 1.0000 & .8518 \\
FakeTT & Event & M-F1 & $+0.08\;[-1.21,+1.29]$ & .9180 & 1.0000 & .9180 \\
FakeTT & Event & M-P & $-0.13\;[-1.23,+0.98]$ & .8494 & 1.0000 & .9061 \\
FakeTT & Event & M-R & $+0.40\;[-1.03,+1.48]$ & .6094 & 1.0000 & .7501 \\
FakeTT & Temporal & ACC & $+2.07\;[+0.74,+3.48]$ & .0579 & .5162 & .1024 \\
FakeTT & Temporal & M-F1 & $+2.04\;[+0.68,+3.51]$ & .0640 & .5162 & .1024 \\
FakeTT & Temporal & M-P & $+2.15\;[+0.77,+3.61]$ & .0574 & .5162 & .1024 \\
FakeTT & Temporal & M-R & $+1.45\;[+0.04,+2.76]$ & .1330 & .6652 & .1774 \\
\bottomrule
\end{tabular}
}
\end{table}

As shown in Table~\ref{tab:app_paired}, FakeSV event effects are consistently about 2.5 points and all paired-bootstrap intervals exclude zero; their BH-adjusted values are 0.0498. No comparison reaches 0.05 under the stricter Holm family-wise correction. FakeTT event effects are near zero with intervals spanning zero, whereas FakeTT temporal effect estimates are positive but uncertain. The exact two-sided sign-flip test has a minimum attainable $p=0.0625$ with five pairs, so these results support consistent effect estimates but not a universal family-wise significance claim.

\subsection{High-Similarity Non-Same-Event Subset}
This diagnostic asks whether a highly similar precedent can still be misleading when it comes from a different event. The subset is generated only from temporal test queries. Among 264 queries whose Top-1 retrieval is not a same-event item, we select
\begin{align}
\mathrm{PCS}_{max} &\ge Q_{0.75}(\mathrm{PCS}_{max}\mid\text{non-same-event}),\\
\mathrm{TSS}_{max} &\ge 0.50.
\end{align}
The resulting PCS cutoff is 0.706581 and yields 62 samples (27 fake, 35 real). The generation script first tries the 75th percentile, then 67th and 50th percentiles only when fewer than 60 samples remain, and caps the subset at 100 by descending PCS/TSS difficulty. This fallback was not activated for the reported subset.

\begin{table}[!t]
\centering
\caption{Performance on the 62-sample high-similarity, non-same-event subset. Values are mean $\pm$ standard deviation across temporal seeds.}
\label{tab:app_pseudo_analogy}
\scriptsize
\setlength{\tabcolsep}{3.0pt}
\resizebox{\linewidth}{!}{%
\begin{tabular}{lrrrrr}
\toprule
Method & ACC & M-F1 & Fake recall & ECE & NLL \\
\midrule
TrueLens (reproduced) & $95.16\pm1.14$ & $95.03\pm1.17$ & 90.37 & 0.1082 & 0.2385 \\
PRME & $94.19\pm0.88$ & $94.05\pm0.87$ & 90.37 & \textbf{0.0608} & \textbf{0.2370} \\
\bottomrule
\end{tabular}}
\end{table}

As shown in Table~\ref{tab:app_pseudo_analogy}, PRME does not improve classification accuracy on this deliberately adversarial subset: its mean ACC and M-F1 are about one point lower, while fake recall is unchanged. Its ECE is substantially lower and NLL is similar. The supported conclusion is therefore narrower than a robustness claim: permission routing improves confidence calibration when highly similar but event-mismatched precedents are present, but the current subset does not demonstrate higher mean classification accuracy.

\clearpage

\begin{table}[!t]
\centering
\caption{Complete comparison on FakeTT under temporal and event splits (\%). $\dagger$ denotes unified baseline results reported by TrueLens; $\ast$ denotes our matched reproduction averaged over five temporal seeds and five event-isolated folds.}
\label{tab:app_full_fakett}
\setlength{\tabcolsep}{3.0pt}
\scriptsize
\renewcommand{\arraystretch}{0.88}
\resizebox{\columnwidth}{!}{%
\begin{tabular}{lcccccccc}
\toprule
& \multicolumn{4}{c}{Temporal}
& \multicolumn{4}{c}{Event 5-fold} \\
\cmidrule(lr){2-5}\cmidrule(lr){6-9}
Method
& ACC & M-F1 & M-P & M-R
& ACC & M-F1 & M-P & M-R \\
\midrule
\multicolumn{9}{l}{\emph{Unimodal}}\\
BERT$^{\dagger}$
& 70.79 & 68.96 & 69.21 & 70.88
& 68.67 & 67.56 & 67.85 & 67.41 \\
ViT$^{\dagger}$
& 64.32 & 64.15 & 65.58 & 66.41
& 70.24 & 68.15 & 69.54 & 68.61 \\
Wav2Vec$^{\dagger}$
& 67.54 & 65.79 & 68.06 & 65.03
& 68.93 & 65.41 & 68.03 & 65.73 \\
\midrule
\multicolumn{9}{l}{\emph{Conventional multimodal}}\\
TikTec$^{\dagger}$
& 66.23 & 66.02 & 65.89 & 66.07
& 60.69 & 60.32 & 60.20 & 60.37 \\
FANVM$^{\dagger}$
& 73.24 & 72.29 & 73.54 & 73.51
& 75.43 & 73.42 & 74.51 & 74.52 \\
CAFE$^{\dagger}$
& 70.81 & 71.19 & 71.89 & 70.13
& 72.79 & 71.01 & 71.77 & 70.13 \\
SV-FEND$^{\dagger}$
& 77.14 & 75.68 & 75.69 & 76.32
& 76.68 & 75.42 & 75.32 & \underline{77.66} \\
FakingRecipe$^{\dagger}$
& 80.01 & 78.23 & 78.19 & 79.31
& 75.25 & 73.90 & 75.34 & 74.24 \\
ExMRD$^{\dagger}$
& 85.01 & 84.12 & 83.29 & 85.55
& \underline{78.14} & 74.90 & \underline{78.73} & 73.76 \\
\midrule
\multicolumn{9}{l}{\emph{Retrieval-augmented}}\\
REAL$^{\dagger}$
& 72.24 & 70.10 & 69.97 & 71.35
& 69.78 & 66.82 & 69.01 & 62.05 \\
TrueLens$^{\ast}$ (reproduced)
& 85.55 & 84.41 & 83.52 & 86.24
& 78.12 & 76.86 & 77.29 & 76.76 \\
\midrule
\textbf{PRME (Ours)}
& \underline{87.63} & \underline{86.45} & \underline{85.68} & \underline{87.69}
& 77.87 & \underline{76.94} & 77.17 & 77.16 \\
\bottomrule
\end{tabular}}
\end{table}

\section{FakeTT Data Analysis}
\label{app:fakett_analysis}
\subsection{Complete FakeTT Main Results}
Table~\ref{tab:main_comparison} gives the compact FakeTT ACC/Macro-F1 comparison, while Table~\ref{tab:app_full_fakett} restores Macro-Precision and Macro-Recall. PRME improves the reproduced TrueLens temporal Macro-F1 from 84.41 to 86.45, while the event-isolated means are effectively tied (76.86 versus 76.94).

\subsection{Complete FakeTT Ablations}
All differences in Tables~\ref{tab:app_fakett_route_modality}, \ref{tab:app_fakett_gating}, and \ref{tab:app_fakett_capacity} are computed directly from the displayed three-decimal full-model means: 86.450 for the temporal split and 76.939 for the event split. Positive event differences are bolded only to indicate a higher mean; they do not imply statistical significance because event-fold standard deviations are approximately 4--6 points.
\clearpage

\begin{table}[!t]
\centering
\caption{FakeTT routing and modality ablations. Values are Macro-F1 mean
$\pm$ standard deviation (\%); parentheses give the difference from Full PRME.}
\label{tab:app_fakett_route_modality}
\scriptsize
\renewcommand{\arraystretch}{0.74}
\setlength{\tabcolsep}{3.0pt}
\resizebox{\columnwidth}{!}{%
\begin{tabular}{lcc}
\toprule
Variant & Temporal & Event 5-fold \\
\midrule
\multicolumn{3}{l}{\emph{Routing controls}}\\
Uniform branch weights & $85.466\pm0.697$ ($-0.984$) & $\mathbf{77.540\pm5.817}$ ($\mathbf{+0.601}$) \\
Rolled weights & $83.865\pm1.117$ ($-2.585$) & $\mathbf{77.343\pm4.298}$ ($\mathbf{+0.404}$) \\
Strong branch only & $83.876\pm1.029$ ($-2.574$) & $76.929\pm5.508$ ($-0.010$) \\
Weak branch only & $83.804\pm0.657$ ($-2.646$) & $\mathbf{77.460\pm4.288}$ ($\mathbf{+0.521}$) \\
No branch only & $84.372\pm1.065$ ($-2.078$) & $\mathbf{77.632\pm5.238}$ ($\mathbf{+0.693}$) \\
Hard relation routing & $84.577\pm1.545$ ($-1.873$) & $\mathbf{77.092\pm4.419}$ ($\mathbf{+0.153}$) \\
Random soft routing & $84.166\pm1.384$ ($-2.284$) & $\mathbf{76.981\pm6.188}$ ($\mathbf{+0.042}$) \\
Random hard routing & $84.752\pm1.895$ ($-1.698$) & $\mathbf{77.348\pm5.805}$ ($\mathbf{+0.409}$) \\
\midrule
\multicolumn{3}{l}{\emph{Modality controls}}\\
Text only & $84.764\pm1.267$ ($-1.686$) & $76.066\pm5.167$ ($-0.873$) \\
Image only & $76.971\pm0.227$ ($-9.479$) & $73.199\pm5.326$ ($-3.740$) \\
Audio only & $68.607\pm1.153$ ($-17.843$) & $67.366\pm5.195$ ($-9.573$) \\
Text + image & $84.233\pm0.996$ ($-2.217$) & $\mathbf{77.323\pm4.936}$ ($\mathbf{+0.384}$) \\
Text + audio & $84.879\pm1.672$ ($-1.571$) & $76.905\pm6.225$ ($-0.034$) \\
Image + audio & $77.098\pm1.344$ ($-9.352$) & $72.506\pm4.509$ ($-4.433$) \\
\midrule
Full PRME & $\mathbf{86.450\pm1.113}$ & $\mathbf{76.939\pm5.218}$ \\
\bottomrule
\end{tabular}}
\end{table}

\begin{table}[!t]
\centering
\caption{FakeTT evidence, gating, fallback, and loss ablations (Macro-F1, \%).}
\label{tab:app_fakett_gating}
\scriptsize
\renewcommand{\arraystretch}{0.74}
\setlength{\tabcolsep}{3.0pt}
\resizebox{\columnwidth}{!}{%
\begin{tabular}{lcc}
\toprule
Variant & Temporal & Event 5-fold \\
\midrule
\multicolumn{3}{l}{\emph{Evidence and internal mechanism cues}}\\
No Strong feature enhancement & $84.653\pm1.332$ ($-1.797$) & $\mathbf{78.090\pm4.085}$ ($\mathbf{+1.151}$) \\
No Strong external prior & $84.933\pm1.261$ ($-1.517$) & $76.757\pm6.458$ ($-0.182$) \\
No Weak external prior & $84.818\pm0.939$ ($-1.632$) & $76.695\pm5.188$ ($-0.244$) \\
No external priors & $83.275\pm1.014$ ($-3.175$) & $\mathbf{77.125\pm4.800}$ ($\mathbf{+0.186}$) \\
No Strong internal cue & $85.157\pm1.664$ ($-1.293$) & $\mathbf{77.855\pm4.800}$ ($\mathbf{+0.916}$) \\
No Weak internal cue & $84.093\pm1.077$ ($-2.357$) & $\mathbf{77.615\pm4.606}$ ($\mathbf{+0.676}$) \\
No No-route internal cue & $84.159\pm0.555$ ($-2.291$) & $\mathbf{77.145\pm5.030}$ ($\mathbf{+0.206}$) \\
No internal cues & $84.749\pm0.248$ ($-1.701$) & $76.754\pm4.426$ ($-0.185$) \\
\midrule
\multicolumn{3}{l}{\emph{Fallback, generic gating, and losses}}\\
No fallback control & $84.972\pm1.936$ ($-1.478$) & $76.871\pm6.204$ ($-0.068$) \\
Mechanism-agnostic MoE & $84.674\pm1.257$ ($-1.776$) & $76.881\pm5.996$ ($-0.058$) \\
No mechanism supervision & $85.020\pm1.314$ ($-1.430$) & $\mathbf{77.420\pm5.887}$ ($\mathbf{+0.481}$) \\
No expert-balance loss & $84.789\pm1.353$ ($-1.661$) & $76.783\pm5.480$ ($-0.156$) \\
\midrule
Full PRME & $\mathbf{86.450\pm1.113}$ & $\mathbf{76.939\pm5.218}$ \\
\bottomrule
\end{tabular}}
\end{table}

\begin{table}[!t]
\centering
\caption{FakeTT expert architecture, expert number, module, capacity, and hyperparameter controls (Macro-F1, \%).}
\label{tab:app_fakett_capacity}
\scriptsize
\renewcommand{\arraystretch}{0.80}
\setlength{\tabcolsep}{3.0pt}
\resizebox{\columnwidth}{!}{%
\begin{tabular}{lcc}
\toprule
Variant & Temporal & Event 5-fold \\
\midrule
\multicolumn{3}{l}{\emph{Expert architecture}}\\
One-layer MLP & $84.505\pm1.825$ ($-1.945$) & $\mathbf{77.033\pm5.517}$ ($\mathbf{+0.094}$) \\
Two-layer MLP & $84.542\pm1.132$ ($-1.908$) & $\mathbf{77.354\pm5.028}$ ($\mathbf{+0.415}$) \\
Three-layer MLP (default) & $\mathbf{86.450\pm1.113}$ & $\mathbf{76.939\pm5.218}$ \\
Four-layer MLP & $84.447\pm1.963$ ($-2.003$) & $76.868\pm4.796$ ($-0.071$) \\
Transformer expert & $84.851\pm1.650$ ($-1.599$) & $\mathbf{77.333\pm5.445}$ ($\mathbf{+0.394}$) \\
\midrule
\multicolumn{3}{l}{\emph{Expert number}}\\
One expert (same architecture) & $85.051\pm0.920$ ($-1.399$) & $\mathbf{77.183\pm5.012}$ ($\mathbf{+0.244}$) \\
One expert (parameter matched) & $84.988\pm1.341$ ($-1.462$) & $76.685\pm4.656$ ($-0.254$) \\
Four merged-mechanism experts & $85.331\pm0.998$ ($-1.119$) & $76.872\pm4.968$ ($-0.067$) \\
Eight experts, no general expert & $84.353\pm0.887$ ($-2.097$) & $76.618\pm4.602$ ($-0.321$) \\
Nine experts (default) & $\mathbf{86.450\pm1.113}$ & $\mathbf{76.939\pm5.218}$ \\
Twelve experts & $84.536\pm1.261$ ($-1.914$) & $\mathbf{76.978\pm4.946}$ ($\mathbf{+0.039}$) \\
\midrule
\multicolumn{3}{l}{\emph{Module combinations}}\\
Internal classifier only & $85.083\pm1.367$ ($-1.367$) & $\mathbf{77.106\pm5.135}$ ($\mathbf{+0.167}$) \\
Three paths + single head & $84.284\pm2.242$ ($-2.166$) & $76.487\pm4.673$ ($-0.452$) \\
Unified evidence + mechanism MoE & $84.397\pm0.823$ ($-2.053$) & $76.252\pm5.835$ ($-0.687$) \\
Three paths + mechanism MoE & $\mathbf{86.450\pm1.113}$ & $\mathbf{76.939\pm5.218}$ \\
\midrule
\multicolumn{3}{l}{\emph{Capacity controls}}\\
Single internal branch (matched) & $85.289\pm0.950$ ($-1.161$) & $76.374\pm5.045$ ($-0.565$) \\
Deep MLP (matched) & $83.923\pm0.872$ ($-2.527$) & $\mathbf{78.543\pm4.304}$ ($\mathbf{+1.604}$) \\
Wide MLP (matched) & $84.347\pm1.896$ ($-2.103$) & $75.876\pm4.575$ ($-1.063$) \\
\midrule
\multicolumn{3}{l}{\emph{Hyperparameter sensitivity (Temporal only)}}\\
Default/best configuration & $\mathbf{86.450\pm1.113}$ & -- \\
Routing temperature $T_r=0.05$ & $84.475\pm0.974$ ($-1.975$) & -- \\
Routing temperature $T_r=0.20$ & $84.435\pm1.411$ ($-2.015$) & -- \\
Retrieval size $k=1$ & $84.403\pm1.254$ ($-2.047$) & -- \\
\bottomrule
\end{tabular}}
\end{table}

\subsection{Split-Dependent Ablation Patterns}
Across Tables~\ref{tab:app_fakett_route_modality},
\ref{tab:app_fakett_gating}, and~\ref{tab:app_fakett_capacity}, Full PRME
reaches $86.450\pm1.113$ temporal Macro-F1 and almost every structural ablation
decreases performance. Removing all external priors
causes the largest gating-related decline (3.175 points), while Weak-only,
mismatched routing, and Strong-only decrease by 2.646, 2.585, and 2.574 points.
This pattern supports the value of sample-dependent routing, external evidence,
and complementary branch fusion when temporally nearby precedents are
available.

The same tables show that the event split behaves differently. Full PRME obtains $76.939\pm5.218$, while
several simpler variants have higher means: the parameter-matched deep MLP
reaches 78.543 ($+1.604$), removing Strong feature enhancement reaches 78.090
($+1.151$), and removing the Strong internal cue reaches 77.855 ($+0.916$).
All of these differences are much smaller than the 4--6 point across-fold
standard deviations. The supported conclusion is therefore not that the
simpler models are better, but that the complete architecture has not shown a
stable event-isolated advantage on FakeTT and may be sensitive to
 event-specific external evidence.

\subsection{Routing and Evidence Transfer}
Table~\ref{tab:app_fakett_route_modality} shows that random soft and random
hard routing reduce temporal Macro-F1 by 2.284 and 1.698 points, and mismatched
routing reduces it by 2.585 points. The temporal
results therefore support aligning route weights with the query's evidence
condition. Under event isolation, however, random hard routing, uniform
routing, and No-only have means 0.409, 0.601, and 0.693 points above Full PRME.
Given the large fold variation, these configurations should be treated as
comparable. The pattern suggests that precedents for unseen events are often
unreliable and that a simpler or internal-evidence-dominant route may be more
stable.

\subsection{Modality Contribution}
As shown in Table~\ref{tab:app_fakett_route_modality}, text is the strongest
individual modality. Temporal Macro-F1 is 84.764 for
text, 76.971 for image, and 68.607 for audio; audio-only is 17.843 points below
the full model. Text+audio is the strongest two-modality temporal setting at
84.879 but still trails the full three-modality model. Under event isolation,
text+image reaches 77.323 ($+0.384$), and text+audio is nearly tied with the
full model. The robust interpretation is that text is the primary FakeTT
signal, image provides useful complementary information, and audio is weak in
isolation; the extra value of three-modality fusion is not stable across
unseen events.

\subsection{Expert Structure, Module Composition, and Capacity}
Table~\ref{tab:app_fakett_capacity} shows that the default three-layer,
nine-expert configuration is best among all tested expert depths and counts on
the temporal split. Event-split means do not show
a monotonic relationship with expert depth or expert number: two-layer MLP,
Transformer experts, and the same-architecture single expert are all slightly
above the full mean, but by substantially less than one fold standard
deviation. Increasing expert complexity is therefore not uniformly beneficial
under event shift.

In Table~\ref{tab:app_fakett_capacity}, the temporal internal-only classifier
reaches 85.083, so the complete model
adds 1.367 points. In contrast, the three-path single-head and unified-evidence
MoE variants are both below the internal-only classifier, indicating that the
permission paths and mechanism experts are most effective when used jointly.
On the event split, the internal-only model is slightly above Full PRME and the
matched deep MLP has the highest mean in the table. These controls prevent the
FakeTT temporal gain from being attributed solely to parameter count, while
also exposing a limitation under strict event isolation.

\subsection{Hyperparameter Sensitivity}
The hyperparameter rows in Table~\ref{tab:app_fakett_capacity} report only
temporal FakeTT sweeps. The default
configuration reaches $86.450\pm1.113$. Setting $T_r$ to 0.05 or 0.20 reduces
Macro-F1 by 1.975 and 2.015 points, and $k=1$ reduces it by 2.047 points. The
available evidence supports the default temporal configuration but does not
establish that it is optimal under event isolation.

\subsection{Summary of FakeTT Findings}
FakeTT event-isolated Macro-F1 is 9.511 points below the temporal result and
has substantially larger variation. Permission-aware routing, external priors,
and complete mechanism gating are consistently useful temporally, whereas the
event split does not show a stable advantage over all simpler controls. The
FakeTT result should therefore be presented as split dependent: PRME improves
retrieval-augmented detection under temporal evaluation but remains
statistically and practically comparable to TrueLens under event isolation.